# Resonating with Machinelike Bodies: The Human-Robot Experience (HRX) Theatre Methodology for Embodied, More-than-Human Prototyping

PETRA GEMEINBOECK
Centre for Transformative Media Technologies, Swinburne University of Technology, Melbourne, Australia, pgemeinboeck@swin.edu.au · ORCID 0000-0001-9023-3649

AUDREY ROCHETTE
Dance Department, Université du Québec à Montréal (UQÀM), Montreal, Canada, rochette.audrey@uqam.ca
ORCID 0009-0003-0938-5293

STEPH HUTCHISON
Independent researcher, steph.hutchison@gmail.com

KRISTINA MAH
School of Computing and Information Systems, The University of Melbourne, Melbourne, Australia, Kristina.Mah@unimelb.edu.au · ORCID 0000-0001-9936-029X

ROB SAUNDERS
LIACS, Leiden University, The Netherlands, r.saunders@liacs.leidenuniv.nl · ORCID 0000-0003-4123-6055

Designing social robots predominantly means making them humanlike in appearance and behaviour, a shortcut that comes at a great cost; it both reproduces social norms and stereotypes and limits what a robot can be as much as what relations we can have with it. This article presents a counter proposition that offers an alternative approach, where a robot's relational and social capacities are enacted in the encounter across differently constituted bodies and a machine's otherness becomes a generative resource for relation-making. Our approach of designing-with favours relational movement dynamics over visual appearance or humanlike behaviours, opening up a robot's unique social potential from its own morphology and material-relational affordances. It places designers in the middle of the encounter, through the Human-Robot Experience (HRX) framework of transcorporeal perspective-taking, making bodily sense of non-humanlike embodiments. In Performative Body Mapping (PBM), whose annotated motion-capture dataset we share here in a first release, dance experts move with costumes, resembling a robot-in-the-making, to develop its expressive, relational movement repertoire, which shapes the robot's mechanical design. The HRX Theatre, our embodied methodology for more-than-human prototyping, shares our HRX tools and skillset to open this relational approach to other researchers and stakeholders. There, participants learn to attune to, move with and understand how they resonate with machinelike, wearable artefacts to discover their relational movement capacities and social roles before a design brief fixes them. Across five workshops with 34 participants (32 with no formal dance training), 31 came to partner with artefacts that many first met as strange, embodying and designing with them a diverse range of human-robot relationships. Together, our framework, methodology and dataset offer HRI a way to design from the encounter itself, letting the robot and its relational potential take shape as the relationship unfolds.

## 1 INTRODUCTION

Robots sharing our social spaces at work, in urban places, or even at home is no longer science fiction. Generative AI now promises to unlock robots' capabilities through a drastic acceleration in machine learning and a language-based understanding of the world. People working and living with, or being cared for by, embodied social agents is rapidly becoming a practical prospect.

The dominant figure of the social robot has remained remarkably stable across the decades that prepared the ground for today's investment and production. Two decades ago, a core goal for designing 'social robots' was to make them appear like an intentional agent (Fong et al. 2003), with 'good' interaction often modelled after human social protocols (Dautenhahn 2014; Lindblom and Alenljung 2020). While this has since been qualified by participatory and context-driven approaches pivoting towards perceived socialness rather than superficial human-likeness (Jastrzab et al. 2024; Axelsson et al. 2022), what has not shifted is the starting point. The 'social robot' is still commonly approached as an artefact whose social capacities are defined from the outset, with designs still predominantly reconstructing humanlike or human-inspired cues for inviting people to interpret it socially and emotionally. The default figure still mimics human traits: a 2022 study observes that "most current robots fall into the category of humanoid robots" (Alves-Oliveira et al. 2022). Reorienting towards socialness thus doesn't challenge human-likeness as the default design horizon, which treats the 'social robot' as an ontologically closed system, a finished product whose relational possibilities are settled before its first encounter outside the lab or factory (Gemeinboeck 2021, 2022).

This article presents a counter proposition to the engrained sociality assumption that the humanoid default materialises and an embodied design approach that puts it into practice, starting from what a robot can become in the relation-making of the encounter between human and robot participants.

## 1.1 Beyond the human mirror

One of the design stories collected by Alves-Oliveira et al. (2022: 9) concerns a robot whose silhouette drew push-back from customers and stakeholders for its "very thin waist and a prominent chest area". The decision to give the robot prominent feminine features, the authors note, was made by the team (without user input), none of whom were women. Stripped to their silhouettes, ten leading humanoid platforms show a similar choice at the scale of the field: the same idealised body repeats with little variation, masculine by default, with exaggerated feminine markers distinguishing the few exceptions (Figure 1). While social robots are "almost always anthropomorphized to a certain degree" (Alves-Oliveira et al. 2022: 12), human-likeness is a design choice that privileges recognisably human features and behaviours over the wider range of relations differently constituted bodies could generate. Perugia et al. (2023) show that the norms this choice carries persist beyond the lab and factory. Judging robots by their appearance, participants read feminine features as more communal and childlike ones as less suited to tasks. Participants' own attitudes counted as well, with the authors reporting "hostile sexism reducing robot's perceived agency" and benevolent sexism increasing it (Perugia et al. 2023: 435). Social norms are thus not only inscribed in these bodies but also manifest in every encounter with them.

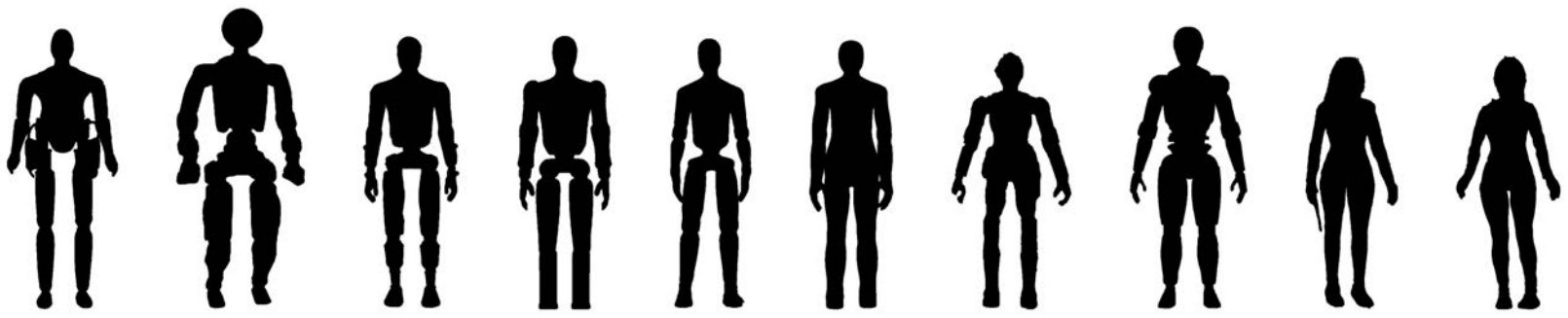

Figure 1. Ten humanoid robots, chosen from listings on technophilosoph.com, March 2026 (heights approximate). Left to right: Tesla Optimus, Boston Dynamics Atlas (electric), Xiaomi CyberOne, UBTECH Walker S1, Figure 03, 1X NEO, Chery AiMOGA, NEURA 4NE1, Moya, Realbotix Aria.

Robertson (2010, 2017) traced how roboticists reproduce gender norms and hierarchies of whose labour counts over a decade ago, yet in the newest wave of LLM-driven HRI, humanoid platforms "remain the most prevalent", apparently "due to their suitability for socially aligned interactions" (Wang et al. 2026). Atanasoski and Vora (2019) expose what this suitability conceals, showing that technological surrogacy does not undo devalued labour but reorganises human–machine relations through the histories and hierarchies of racial capitalism and patriarchy.

We thus consider mirroring the human or humanlike features a design shortcut that comes at a great cost, perpetuating norms of the human (Castañeda and Suchman 2014; see also Suchman et al. 2026) and of human labour (DeFalco 2024) that arrest both bodies and things in mimicry and servitude, limiting what a robot could be as much as what relations we could have with it (Gemeinboeck 2022; Gemeinboeck and Saunders 2023). Deciding in advance what is social about an encounter, the shortcut also masks a machine's difference, and with it what the encounter itself might generate. What if, instead, we looked beyond norms of human-likeness as the ground of sociality and attended to what differently constituted bodies can generate together?

## 1.2 A differentiated starting point

Our counter proposition offers an alternative path, answering a call by two leading scholars in science and technology studies, Castañeda and Suchman, who argued in *Robot Visions* that "[w]hat might be needed is a more differentiated set of starting points for the robot, that admit possibilities for multiple kinds of bodies and associated capacities" (2014: 340). In 2015, our Machine Movement Lab (MML) project set out to explore robot design through the aesthetic[1] and material potential of a machine's otherness as a generative resource for relation-making. This shift counters the view of the robot as a finished product by adopting a relational ontology (Suchman 2007; Barad 2007; see also Treusch 2021) that repositions it as having the capacity to become an active participant precisely because of its machinelike embodiment. Where the humanoid default limits what a robot can be, MML seeks to open a more-than-human[2] playground for encounters between different kinds of bodies. To materialise this experimental playground, we have developed a transdisciplinary practice-based research platform at the nexus of creative robotics, dance and choreography, performance-making, AI, experience design, and feminist new materialism (Gemeinboeck 2021).

At the heart of our MML platform are two embodied mapping methods that allow us to step into an other-than-human[3] body's perspective and probe its relational potential. In Performative Body Mapping (PBM), dancers inhabit and move with a costume shaped like a robot-in-the-making, while Relational Body Mapping (RBM) widens this exchange into constellations of interconnected bodies and artefacts (Section 2). Drawing on this mapping data, we designed, built, and refined the Cube Performer, a robot plain and abstract in shape yet articulate and evocative in motion. It shows how a kinaesthetic dialogue can open up meaningful more-than-human encounters with machines (Section 2.3). From this platform grew our Human-Robot Experience (HRX) framework (Gemeinboeck and Saunders 2023), which articulates this attunement-oriented, embodied approach as transcorporeal[4] perspective-taking. This article puts the HRX Theatre centre stage, a participatory format we developed through a series of iterative workshops that opens this practice to designers, engineers and other HRI stakeholders, bringing together the HRX Toolbox of concepts, methods and practices developed over the past decade. HRX thus shifts the design question from how a robot should look and behave to what relations a particular human–machine configuration can bring forth.

This shift opens up a much wider range of robot embodiments, machinelike yet evocative and relational through their own material potential rather than a personality or identity scripted onto them.[5] With these varied embodiments also comes a wider range of relationships, beyond interpersonal and pet-like templates and towards relations we do not yet know (Section 5.2). We call this approach designing-with (Section 2.1), placing designers (and HRX Theatre participants) in the middle of the encounter, where these relations take shape and become material for design. Participants' accounts across our HRX Theatre workshops show that this shift can take hold within a day or less, as an artefact they first met as strange becomes a partner to move with (Section 4).

---

[1] Aesthetics here, in the relational-performative sense developed in Gemeinboeck (2021), names how the differences between bodies and things set meaning-making in motion, not how a robot looks (Section 2.4).

[2] More-than-human refers to a relational ontology in which human and nonhuman entities emerge and transform through their material encounters rather than preceding them (see Barad 2007; Section 2.1).

[3] We use "nonhuman" as the general qualifier for bodies, agencies and temporalities that are not human, and "other-than-human" where a body is set in relation to human bodies or more-than-human constellations or practices.

[4] We take transcorporeal from Alaimo's (2010) trans-corporeality, which understands human corporeality as always intermeshed with the more-than-human world. Here it names the transcorporeal exchange of forces between human bodies and machine artefacts that HRX cultivates through movement.

[5] A personality scripted onto a robot may raise expectations of human-level cognition and empathy and "beguile vulnerable users through an illusory sense of experiencing a mutual relationship" (Gemeinboeck 2021: 3; see Turkle 2011). Such illusions may lead people to believe that a robot has emotions and cares about them, which Sharkey and Sharkey (2021) identify as deception, intended or not, weighing particularly on children and older people. We argue that machinelike robots, whose relationality is enacted in the encounter rather than suggested by appearance or behaviour, expose stakeholders to fewer of these deceptive illusions (see Gemeinboeck 2021; Gemeinboeck and Saunders 2022b).

## 1.3 Related research and allied practices

A growing community of researchers and practitioners in and around HRI foregrounds movement, embodiment and performance-making as resources for relation-making rather than as means to an expressive facade. The section looks at relevant research along three core strands of our HRX approach:

*Choreographic knowledge as design knowledge.* The first strand considers how movement and dance expertise can inform how we design robots and what they can do. LaViers and Maguire (2023) present movement analysis as an embodied framework through which movement qualities, choreography and somatic practice can broaden design possibilities for expressive robots. Duval et al. (2026) bring Movement Observation-Analysis into dialogue with swarm robotics by developing a shared vocabulary for exploring expressivity and meaning-making in robotic-swarm performance. Bacula et al. (2020) propose "dance prototyping" to leverage iterative choreographic processes and dancers' movement expertise in designing and testing expressive multi-robot group behaviours. Jochum et al. (2014) draw on puppetry to develop expressive choreography and control for robotic marionettes, while Jochum and Derks (2019) use dance improvisation with a non-anthropomorphic mobile robot to examine embodied interaction and how different dancers elicit unexpected choreographies.

*Embodied, improvised and speculative enactment as a prototyping method.* Here, embodied enactment becomes a prototyping instrument for exploring relational qualities before robotic form and behaviour are fixed. Sirkin and Ju (2014) engage actors, dancers, and puppeteers in improvised encounters, manually animating and remotely controlling everyday objects to explore expressive robotic behaviours. Weir et al. (2026) propose puppet prototyping, in which designers and users animate low-fidelity physical prototypes to explore relational qualities before technical implementation. Alcubilla Troughton et al. (2026), by contrast, begin with an existing robotic platform, Fizzy, and combine speculative enactments by performing-arts practitioners with participatory workshops to explore how its material capacities and constraints can shape movement-based interactions.

*Machinic difference as a generative resource for arts-led inquiry.* Rather than primarily applying performance knowledge to robot design, arts-led practices employ aesthetic encounters as a mode of inquiry, harnessing differences between bodies, materials and capacities to generate unfamiliar relations and embodied knowledge. Demers' *The Tiller Girls* (2010; Demers 2016) brings together 32 simple robotic performers whose seemingly chaotic yet rhythmic hopping produces rich relational dynamics, despite, or perhaps because of, their machinelike nature. Đurić and Walton (2026) stage first encounters with a stone-robot swarm (deploying autonomous robotic vehicles beneath the stone disguise), using its opacity and nonhuman temporality to explore empathy as arising through prior bodily implication rather than recognition. Vorn, Howes and Villeneuve's *Grace State Machines* (2007) explores kinaesthesis and perception through an intimate dialogue between an abstract machine and a human dancer, while Donnarumma's performance practice explores human–machine embodiment as hybrid and co-dependent (2017). Simon Penny's historic *Petit Mal* (1989–2005) is an autonomous robotic sculpture whose eccentric double-pendulum mechanism produces behaviour specific to its physical embodiment, drawing visitors into improvised bodily exchanges without relying on anthropomorphic representation (Penny 2016).

Across these strands, movement qualities, timing, touch and spatial alliances displace human-likeness as the primary means through which relationality is enacted. HRX draws these approaches together and makes a specific methodological move that treats first-person, transcorporeal experience as the primary site and design material. Rather than principally analysing movement, animating an artefact, or staging a relation for observation, HRX begins within the encounter, using bodily attunement to meet the artefact in its difference and to design with what emerges.

## 1.4 Designing-with: a roadmap to the middle of the encounter

HRX attends to human-robot encounters as embodied, situated experiences in which human and robot are co-constituted and that we design-with, rather than interactions between two separate agents that we design for. Designing-with (Gemeinboeck 2021) treats design and encounter as one continuous process, taking the artefact's difference as a generative resource, and making attunement, rather than control, the primary design orientation. Grounded in feminist new materialism (Barad 2007; Section 2.1), designing-with holds that relationality and meaning-making are neither built into an artefact nor projected onto it but enacted across differently constituted bodies. It thus foregrounds the encounter as the site where relational capacities emerge and become perceptible and negotiable as design material, before formulating them as concepts, specifications or design propositions. The artefact brings into this exchange its own capacity to become an active participant, mobilising reciprocal feedback loops that transform both the artefact and the bodies moving with it (Sections 2.3.2 and 5.2).

This article lays out how our approach of designing-with materialises through the HRX framework and our embodied-material practice, and how the HRX Theatre shares it with other researchers and stakeholders. First, it further develops the HRX framework (Gemeinboeck and Saunders 2023) around transcorporeal perspective-taking as a recursive trajectory of attunement, embodied empathy and resonance, rendering participants' shifts in attention, connection and bodily boundaries available as design knowledge. Second, it presents the HRX Theatre, an embodied methodology for transcorporeal prototyping of robots that scaffolds the use of the HRX Toolbox and renders the framework's concepts experiential. Third, it shares the first release of the PBM dataset, annotated motion-capture data of a more-than-human movement language for a robot-in-the-making, which extends designing-with beyond the HRX Theatre (Sections 2.3.2 and 5.1; Appendix A). These claims are grounded in the five HRX Theatre workshops through which the methodology was iteratively developed and refined, and in thematic mappings of participants' Relational Body Maps and questionnaire responses.

Section 2 traces designing-with through our performance-making, from PBM, RBM and the Cube Performer to the HRX framework. Section 3 sets out the HRX Theatre's four stages as they evolved across five workshops, including the HRX attunement protocol and inside-out design methodology (Table 1). Section 4 maps how participants articulated their journey in Relational Body Maps and questionnaires, and follows five groups through the diverse relationships they enacted. Section 5 draws the contributions together, situates them against practices of puppetry, animation and participation in HRI, and considers limitations and future work, before Section 6 returns to body and artefact becoming something other through difference-in-resonance. Appendix A documents the PBM dataset.

# 2 DESIGNING-WITH: EMBODIED ENCOUNTERS AS DESIGN INQUIRY

The HRX Theatre is an enactive method for investigating how human–robot relations take shape in embodied encounter, beginning from the premise that relational possibilities reside neither in the human participant nor in the robot but emerge through situated configurations of bodies, artefacts, movement, space and attention. Extending the more-than-human performance-making of our MML project into a movement-focused participatory methodology, the HRX Theatre makes bodily exploration, material negotiation and relational transformation the medium of design itself. Participants enter an embodied encounter in which what the artefact can do relationally takes shape together with their own possibilities to act, move and relate.

This section follows designing-with as it materialises, from the approach itself (Section 2.1) through our performance-making (Section 2.2), body-mapping methods, robot design and PBM dataset (Section 2.3) to the HRX framework of transcorporeal perspective-taking, which articulates how the approach works (Section 2.4).

## 2.1 From designing for the encounter to designing-with the encounter

We introduced designing-with (Gemeinboeck 2021) as an HRI-oriented approach to more-than-human design, drawing its "with" from Haraway's (2008) becoming-with and her observation that embodied communication is "more like a dance than a word" (26). Designing-with joins more-than-human design in HCI, which accounts for nonhuman actors, "such as animals, plants, and microbes but also autonomous technologies" (Poikolainen Rosén et al. 2022). Where that literature identifies "a lack of more-than-human-centred design methods" (Poikolainen Rosén et al. 2022: 21), designing-with enacts the shift as a materially specific, embodied practice that places designers inside the encounter, unsettling the hierarchical separation of designing subject and designed object.

No design stays neutral towards the relations it facilitates. Designers and engineers find themselves "in the midst of a dynamic meshwork of configurings", where it is "impossible to avoid boundary-making or material manifestations of our assumptions" (Gemeinboeck 2021: 5). A humanoid robot draws such boundaries as firmly as an abstract artefact, settling in advance which of its capacities count as social. Designing-with keeps them negotiable in the encounter, turning their enactment into material for design. More-than-human here names this co-participation, in which a machine's difference is neither an obstacle to overcome nor a surface for projection but a co-participant in what the encounter makes possible.

With Barad (2007), we understand human–robot encounters as phenomena constituted through intra-action. Where interaction begins from separately bounded entities that bring pre-existing capacities to an exchange, intra-action holds that boundaries, capacities and meanings are enacted within specific material arrangements. Human and nonhuman participants thus become differently capable together, and asymmetrically so, since "persons and artifacts do not constitute each other in the same way" (Suchman 2007: 269). Designing-with attends to these enactments, taking the situated phenomenon, rather than an isolated person facing an independently defined robot, as its site of inquiry, and opens it to bodily investigation.

## 2.2 Performance-making: movement as a site of meaning-making

In the MML project, we deliberately chose to design with simple, abstract geometric artefacts that resist easy anthropomorphic interpretation and harness instead the generative, meaning-making potential of movement dynamics to open up relational possibilities (Gemeinboeck 2021; Gemeinboeck et al. 2026). Performance-making, operating as a situated, enactive approach, allows us to mobilise this juxtaposition of a regular, solid shape and rich, dynamic movement as experiential inquiry into these other embodiments and their relational possibilities. It brings performers, artefacts, movement scores, soundscapes, sensing and actuation systems, spatial conditions and practices of attention into constitutive interplay, composing the conditions in which new alliances and configurations can emerge, break down and be reconfigured.

The two human–robot performances we developed, *Dancing with the Nonhuman* and *Alloyed Bodies*, aesthetically mobilised the boundary-making capacities of all performers involved: dancers, cube artefacts,[6] and MML's robot, the Cube

[6] In our performance-making practice, artefacts serve as wearable robot costumes and also act as co-performers. Our cube costumes are made of a sturdy aluminium extrusion frame with lightweight plywood panels; they and the Cube Performer share the same dimensions, $75 \times 75 \times 75$ cm (Gemeinboeck 2021).

Performer. Where choreography is often read as a fixed sequence of instructions for bodies, human or robotic, to execute, our choreographic scores keep alliance-making open as elastic scaffolds for emergence and resonance, offering performers spatiotemporal propositions while leaving room for improvised response. Material and technical constraints, in turn, become generative conditions of the encounter.

Making our performances challenged us to find ways of scaffolding encounters that facilitate rather than close down emergence (Gemeinboeck et al. 2026), and the HRX Theatre carries these insights to stakeholders through participatory, more-than-human prototyping.

## 2.3 Mapping bodies and things: PBM and RBM

HRX Theatre's embodied prototyping and kinaesthetic attunement strategies build on two interrelated mapping practices, PBM and RBM. PBM allows human bodies to develop an inside knowledge of the embodiment characteristics of a robot-in-the-making through a situated performer–costume coupling; RBM foregrounds the encounter and unfolding relationships by widening the relational scope to mobilise and redistribute that knowledge across changing constellations of bodies, artefacts and in-between spaces. Together they operationalise designing-with by making material negotiation both a mode of inquiry and a source of form, movement and relational possibility.

The following introduces PBM through ConCurrent, a core motif of *Alloyed Bodies [MEL-1-1-1]*. In this 15-minute performance, which builds on *Alloyed Bodies [BNE-3-3-1]* (2024),[7] a dancer improvises with a PBM cube costume and the Cube Performer.

### *2.3.1 PBM: moving-with a robot-in-the-making*

In the earliest design stage, PBM involves experimenting with shapes and materials (Gemeinboeck and Saunders 2017; Section 5.3), before the selected shape becomes a low-fidelity prop, serving as a wearable costume. In MML, we worked with two costume shapes, a tetrahedron and a cube (Figure 2), whose plain, regular shape, once inhabited and moved-with, quickly loses its static qualities and opens a surprisingly wide space for relational meaning-making (Gemeinboeck 2021). The cube costume allows dance performers, and HRX Theatre workshop participants (Sections 3 and 4), to feel into, inhabit and learn to move-with it rather than simply move it (Figure 3). Dancers bring the necessary embodied attunement skills to this more-than-human coupling, as they cannot simply carry their human movement into it. The costume's walls, weight and edges redirect every push and shift, so that the dancer's expressive explorations and the cube's material affordances co-shape a hybrid movement through strategic bodily contact, in a reciprocal force-play between centrifugal pressure and centripetal resistance or felt sensation (Gemeinboeck et al. 2026; see also Fuchs and Koch 2014). Harnessing dancers' expertise here provides not a blueprint but a way of proceeding, how to attune to, negotiate with and move with an other-than-human embodiment.

With the shape selected, designing-with unfolds as a robot design process across three further PBM design stages (Gemeinboeck and Saunders 2023: 55), each working through the costume standing in for the robot-in-the-making:

- *Embodied attunement* to the robot's material and relational affordances, the stage the HRX Theatre takes up with participants (Section 3).
- *Developing a movement language* with the robot's morphology and its unique capacities.

[7] *Alloyed Bodies [BNE-3-3-1]* (2024) is a one-hour, semi-structured, improvisational performance for three dance performers, three cube costumes and the Cube Performer, premiered in the juried ISEA 2024 Creative Program, Brisbane, 25–27 June (Gemeinboeck et al. 2026). *Alloyed Bodies [MEL-1-1-1]*, co-choreographed by the first two authors, was developed for the HRX Theatre workshop and performed in our two most recent workshops, in 2025 (Sections 3.1 and 3.2). *Alloyed Bodies* drew on and expanded our *Dancing with the Nonhuman* performance series (2022–23; Gemeinboeck 2026).

- *Capturing the hybrid motion of the performer–costume coupling*, from which the robot's mechanics are derived (Section 2.3.2).

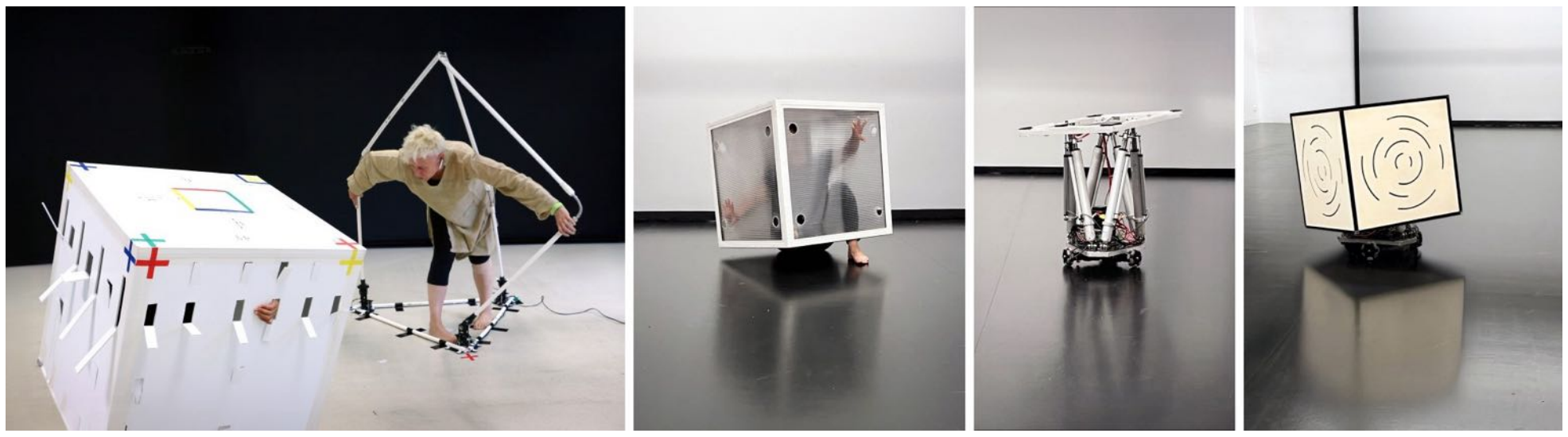

Figure 2. From PBM to the Cube Performer, 2016–2025. Left to right: the 'Broken Tetrahedron', with Tess de Quincey, conversing with a cube costume; the cube costume, with Audrey Rochette; the robot's mechanical frame; the Cube Performer. Photos: P. Gemeinboeck.

ConCurrent literally performs this coupling, foregrounding the relational potential of the differences between dance performer and cube costume. In this scene, the dancer fully inhabits the costume, and together they meet the Cube Performer as one body. The two cubes sway across the floor, pivot on corners in counterpoint and generate shifting geometric alignments and percussive rhythms, at times almost indistinguishable as robot and costume.

Moving-with the cube costume, Audrey needs to firmly ground herself and anchor her points of contact, pushing outwards against its walls, and carefully attend to the cube's material affordances. She recounts growing 'impatient' early in the process, because she 'couldn't manage to control' the costume. Instead, she had to learn to listen to the artefact, until its resistance became something to receive and work with rather than overcome. In her words, "listening to the behaviour of the material transformed a simple strategy of manipulation into a conscious dialogue," in which "sensing and acting overlap in a perpetual loop" and "the movement produced is not solely mine" (Rochette and Gemeinboeck 2022).

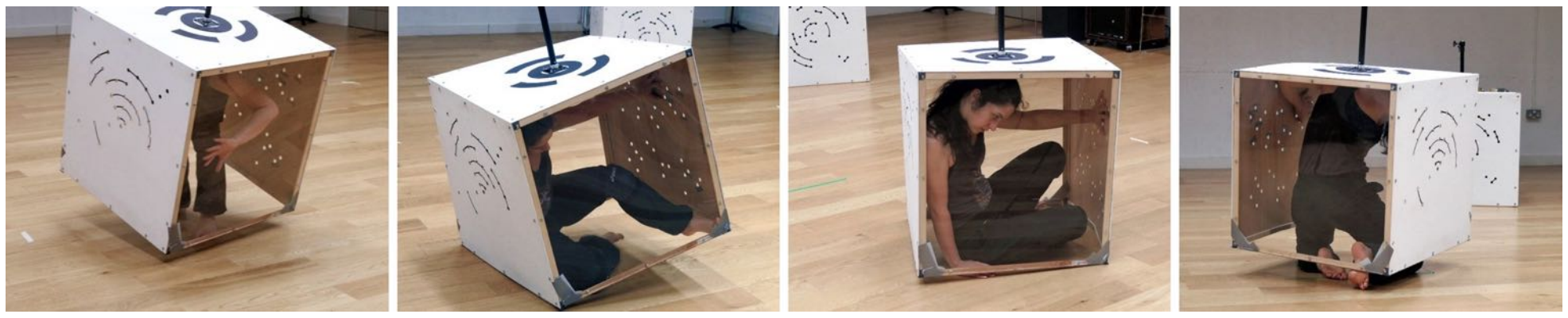

Figure 3. Four ways of moving-with the cube in PBM, with Audrey Rochette, Falmouth, 2018. Video stills: P. Gemeinboeck.

### *2.3.2 The Cube Performer: from PBM to co-performer*

ConCurrent also shows how PBM turns this transcorporeal dialogue into more-than-human robot prototyping. Resembling the cube costume as a robotic twin, the Cube Performer grew out of PBM's designing-with process. Where social robot design has predominantly sought to make robots move and behave like humans, often by learning from human demonstration (Billard et al. 2008; Abe 2022), PBM started from the question of how a robot might move and become relational through its own machinic embodiment (Gemeinboeck et al. 2026). Learning from demonstration confronts the correspondence problem of mapping movement between two very different embodiments (Dautenhahn et al. 2003), and the PBM costume delegates much of this mapping to the dancer's kinaesthetic expertise, so that a robot can learn from movement already shaped by the cube's material-relational possibilities, developing movement qualities that human bodies can empathise with 'without simply reperforming human movements' (Gemeinboeck 2021: 6). Built to the cube costume's dimensions to preserve the scale and relational affordances explored through PBM, the robot owes its mechanical design to an analysis of over 10 hours of PBM motion capture (Gemeinboeck 2021: 7; Appendix A). The Cube Performer reinterprets this motion capture data through its own material embodiment and machine learning, growing a movement repertoire that opens new relational nuances and possibilities for the dancers in return (Gemeinboeck et al. 2026).[8]

In *Alloyed Bodies*, the Cube Performer becomes a co-performer not because it is assigned a theatrical character but because of its situated, relational movements and how they co-shape unfolding relationships. Audrey, for instance, allows its trajectories to redirect her own, takes up or counters its rhythms, and renews her perspective with each passage. This recursive movement from costume to embodied trace, from trace to robot, and from robot back into performance-making (Figure 4) replaces a linear design sequence in which designers first specify a robot and users encounter it later. PBM motion-capture recordings of Audrey coupled with the cube costume form the first PBM dataset release, with her movement coding grounded in Movement Observation-Analysis (MOA; Harbonnier et al. 2021; Section 5.1; Appendix A).

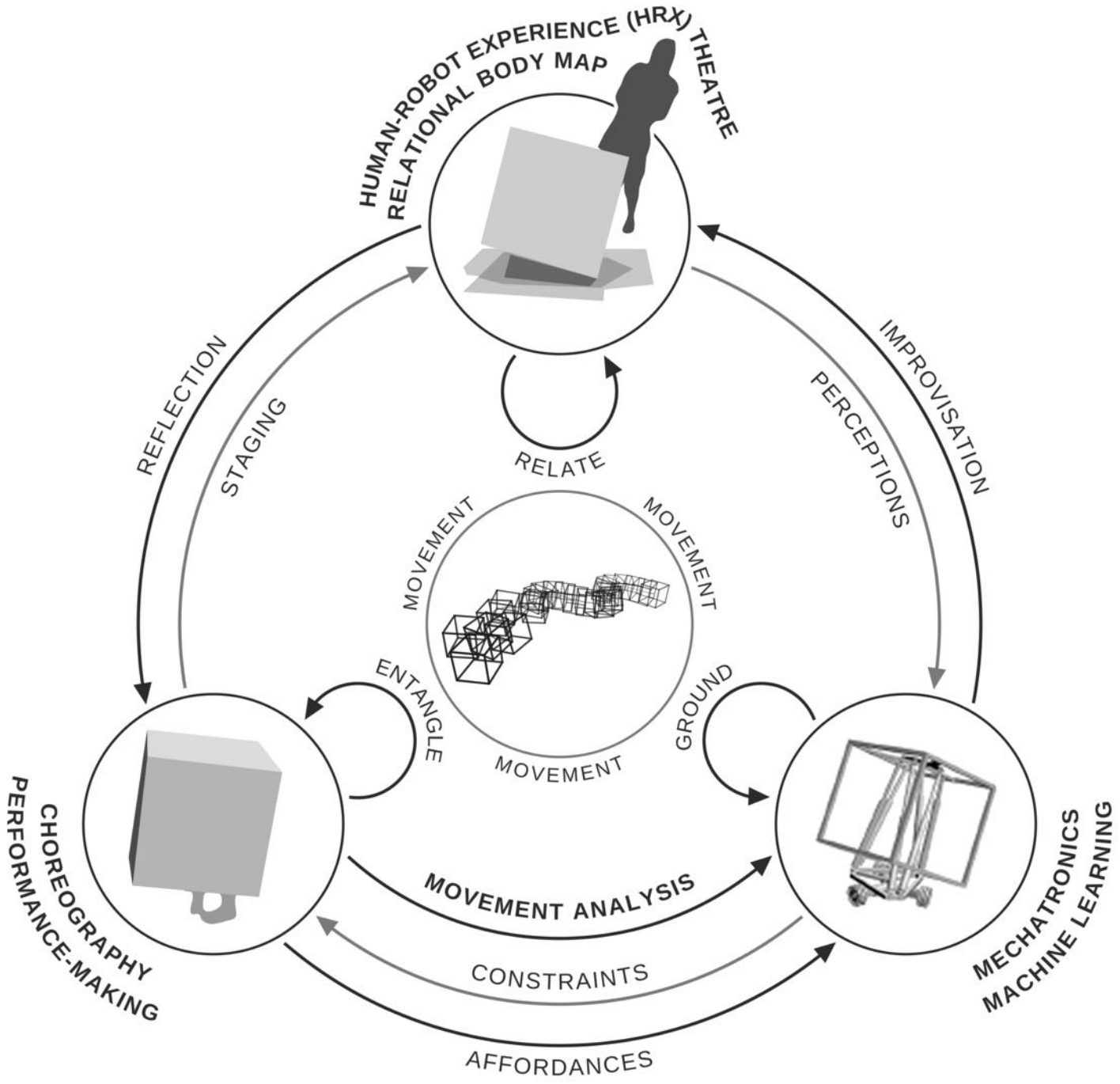

Figure 4. The PBM ecology. Developed from Gemeinboeck and Saunders (2022a).

### 2.3.3 *RBM: bodies and cubes extending one another*

RBM expands the performer–costume coupling to larger, nested human–robot constellations of several bodies and artefacts (Gemeinboeck and Saunders 2023; Figure 5). Material edges and openings or spatial alignments and orientations serve as elastic thresholds for exploration and mutual shaping, rendering apparently stable boundaries porous and open to transformation. RBM consists of choreographic strategies and dramaturgical perspectives aimed at fostering both performers' and participants' attunement to the patterns that differently constituted bodies and things generate as they reshape one another without becoming the same, each drawing bodies and artefacts into closer entanglement while foregrounding their constitutive differences.[9]

[8] We then worked out its choreography in *Alloyed Bodies* with both cube robot and performer-costume couplings, in an 'iterative feedback loop between human generation and robotic reinterpretation' (Gemeinboeck et al. 2026: 11).

Body and thing co-compose each other differently across all performance scenes, negotiating, extending, resisting and reconfiguring one another. We refer to this reciprocal, transformational co-constitution as bodying-thinging (Gemeinboeck 2021: 8). The term draws on Manning and Massumi's (2014: 39) notion of movement as that which "bodies-forth", through which a body takes form, and Heidegger's (1971) thinging, which untethers the thing from its utility as an object. The dancer does not simply animate the cube, rather the cube begins to body forth through her, while her body begins to thing forth, becoming attuned to the strange embodiment and learning to move-with or extend through it. Furthermore, bodying-thinging traces the continuous coupling-differentiating-resonating-with that unfolds as performers and artefacts intra-act (Gemeinboeck et al. 2026).

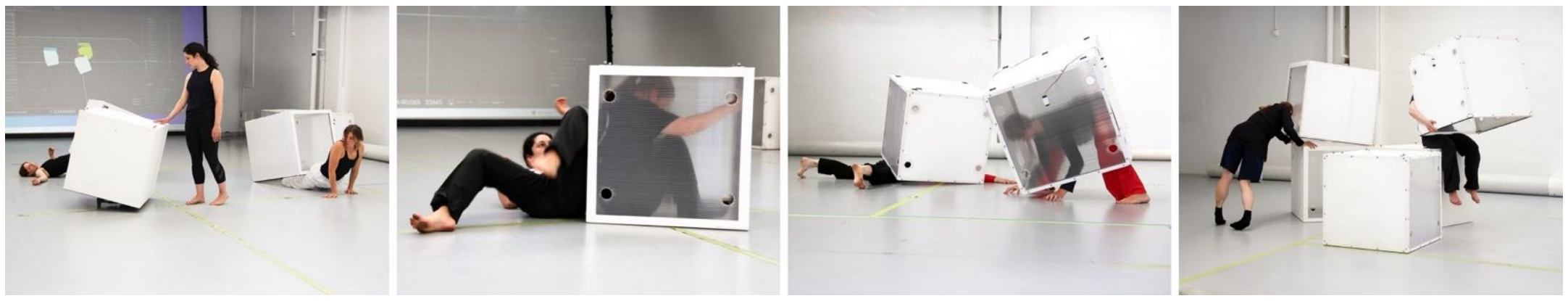

Figure 5. RBM experiments, 2022–2024, with A. Frahn-Starkie, S. Hutchison, S. McKenna, F. Palmerson and A. Rochette, Melbourne. Photos: P. Gemeinboeck.

## 2.4 The HRX framework of transcorporeal perspective-taking

HRX is an embodied-material inquiry into emerging relational possibilities, tensions, alliances and dependencies and how they take shape as we encounter other bodies, making these available for resonating-with, moving-with and designing-with.

Our designing-with begins with transcorporeal perspective-taking, which, practised by dancers in PBM and re-enacted in *Alloyed Bodies* (Gemeinboeck et al. 2026), fosters bodily ways of perceiving, making sense of and resonating with different embodiments, and encompasses attunement, embodied empathy and resonance. Within the HRX framework (Gemeinboeck and Saunders 2023), grounded in a relational-performative aesthetics (Gemeinboeck 2021) and feminist new materialism (Barad 2007; Gemeinboeck 2022), this work unfolds as a transformative trajectory. Attunement can be scaffolded through protocols and scores, while embodied empathy and resonance emerge within the encounter and, in turn, reshape how participants attune, a recursion that links changes in bodily sensitivity to emerging relational meanings while keeping the encounter's outcomes open.

This perspective-taking finds a parallel in De Jaegher and Di Paolo's (2007) concept of participatory sense-making, in which meaning is generated and transformed between participants and the unfolding interaction. Fuchs and De Jaegher (2009: 465) describe the experiential dimension of this interplay as mutual incorporation, "a process in which the lived bodies of both participants extend and form a common intercorporality". Where participatory sense-making presupposes sense-making agents on both sides of an interaction, HRX attends to an apparently inert artefact as a co-participant. Alaimo's (2010) trans-corporeality, which locates human corporeality in its "material interconnections … with the more-than-human world", opens this coupling to things, and bodying-thinging brings the two together, as the felt coupling of intercorporality unfolds, asymmetrically, across a human body and a thing co-constituting each other in the encounter (Suchman 2007; Gemeinboeck and Saunders 2023).

[9] We refer to these as interference patterns (Barad 2007; Haraway 1997), serving as dramaturgical lenses and choreographic scaffolds in performance-making. Four of them, becoming-hybrid, becoming-with, becoming-tentacular and becoming-world, organise *Alloyed Bodies*' compositional structure. For more detail, see Gemeinboeck et al. (2026).

Both PBM and RBM extend this notion of intercorporality, cultivating transcorporeal attunement with an other-than-human embodiment. Attunement here is the transcorporeal exchange of forces through which a dancer comes to sense the weight, edges and resistance of a cube that is neither a lived body nor simply an instrument (see Fuchs and De Jaegher 2009: 472) as part of her own movement, and through which the cube, in turn, takes part in shaping it. The costume thus co-shapes sense-making (Gemeinboeck 2021), its size, weight, geometry and material affordances organising how relational possibilities take shape and become intelligible. Through RBM, attunement moved from a precondition observed in the PBM dancer–cube encounters to a capacity it deliberately cultivates in the HRX Theatre, and it is in this sense that we speak of transcorporeal prototyping, empathy and resonance.

Opening the encounter to sense-making with simple, non-humanlike artefacts as co-participants, transcorporeal perspective-taking lays the ground for empathy and resonance without projecting human emotions onto them. Embodied empathy here follows Despret's (2013) account of scientists' embodied engagements with animals, in which "feeling/seeing/thinking bodies … undo and redo each other" (61) as one "delegates to one's body a question that matters and involves other beings' bodies" (69–70). Bodying-thinging extends this reciprocal yet asymmetrical undoing and redoing to encounters with artefacts.

Transcorporeal resonance, the felt, transformative state that attunement and empathy open up, emerges precisely because of, not despite, the differences between bodies and things, which we conceptualise as difference-in-resonance (Gemeinboeck et al. 2026). Froese and Fuchs (2012) show that inter-bodily resonance can give rise to self-sustaining interaction patterns that go beyond what either partner generates alone. In encounters with artefacts, meaning arises with how the artefact actively extends towards us, how it body-things, and how this resonates with us as we extend towards it in response (Gemeinboeck 2021). Difference-in-resonance unfolds in both directions, opening unexpected alliances in which body and thing become more than the sum of their parts, as well as holding awkward or fragile configurations that arise from resistance or hesitation (see Gemeinboeck et al. 2026). This can become the point at which the relation takes hold, as when Audrey's impatience with the cube turns into listening to its resistance (Section 2.3).

In this light, a relational-performative aesthetics, concerned with 'rendering differences relational' (Gemeinboeck 2021: 5), foregrounds the encounter's intra-active enactment as embodied meaning-making, mobilising HRX's designing-with through difference-in-resonance.

The following section shows how the HRX Theatre opens designing-with to others as participatory relation-making, inviting participants to attune, empathise and resonate with unfamiliar machinic embodiments from inside the encounter.

# 3 THE HRX THEATRE METHODOLOGY

## 3.1 Scaffolding the encounter

The HRX Theatre stages transcorporeal perspective-taking (Section 2.4) as a journey that carries participants from initial somatic awareness to speculative relationship prototyping. The aim is for participants to gradually transform their relationship with simple, abstract artefacts, from viewing them as mere objects or 'costumes' to experiencing and designing-with them as active participants, collaborators or co-performers (Gemeinboeck et al. 2026). The HRX Theatre workshop scaffolds this shift across four stages (Table 1), two each in the morning and afternoon. Kinaesthetic awareness (Stage 1) sensitises participants to their own movement capacities, and to other bodies and the environment. In the transcorporeal encounter (Stage 2), participants meet the artefacts bodily for the first time, and begin to undo habits of handling and relating to things. Soma-material attunement (Stage 3) deepens this through the HRX attunement protocol, developing attention to the artefact's particular affordances and emerging possibilities and how the artefact extends their bodies and their bodies extend it in turn. More-than-human prototyping (Stage 4) hands the creative process to participants, who apply these sensitivities and skills to create speculative relations with the artefacts, from the inside out. Staging transcorporeal perspective-taking opens new relational possibilities for HRI design, letting participants trial meaningful relations, roles and movement qualities, and experience or challenge the embodied, social imaginary of human-robot relations before it hardens into a technical prototype.

Table 1. The HRX Toolbox. Methods developed for the HRX Theatre workshops, as part of our performance-making practice.

| Tool | Function in HRX Theatre | Stage | Concept or practice | Site of Making |
| --- | --- | --- | --- | --- |
| **Performative Body Mapping (PBM)** | A performer or participant inhabits a low-fidelity costume of a robot-in-the-making, attuning to its material-relational affordances and learning to move-with it. | 3, 4 | Designing-with; moving-with; bodying-thinging | MML experimental studio practice with dancers, since 2015 |
| **Relational Body Mapping (RBM)** | Expands PBM's body–costume coupling to constellations of bodies and artefacts, for performers or participants to explore social-relational possibilities. | 3, 4 | Bodying-thinging; performance-making; difference-in-resonance; designing-with | Performance-making practice; *Dancing with the Nonhuman* and *Alloyed Bodies* |
| **HRX attunement protocol** | Guides participants into soma-material attunement for more-than-human prototyping in four steps. | 3 | Transcorporeal perspective-taking; designing-with | Emerged in performance-making practice, formalised for the HRX Theatre |
| **Inside-out design methodology** | Scaffolds more-than-human prototyping through four phases: Embodiment, Emergence, Expansion, Embedment. | 4 | Designing-with; difference-in-resonance | Developed for the HRX Theatre, mirroring our performance-making process |
| **Relational Body Map** | Combines body contour with cube outline, for participants to map their bodily state, impression of the artefact and felt connection. | 1, 4 | Bodying-thinging; transcorporeal resonance | Developed for the HRX Theatre, extending somaesthetic body maps |
| **RBM soundscape** | Amplifies and embeds the costume's movement. Participants play it like an instrument, and it co-shapes their movement. | 4 | Performance-making; RBM; designing-with | RBM and performance-making; final version maps sounds from the generative *Alloyed Bodies* soundscape |

We developed these four stages across five workshops held since late 2023, each responding to what we had observed in the one before.[10] The workshops thus formed a chain of iterations rather than variations on a fixed model, developing the exercises and gradual attunement stages and our own skill as facilitators in introducing participants to relation-making with the artefacts. Two shifts were most significant, in who enacts the couplings and in how we scaffold their exploration. In Vienna (VIE'23), we assumed that participants could not enact the couplings in such a short time. At ISEA'24, we offered them a choice, and two of three groups opted to enact their relationships themselves, while only one collaborated with a dance performer. At OzCHI'24, our first full-day workshop, we therefore decided to spend more time coaching participants to develop and enact the couplings as performers and witnesses, without requiring any of them to inhabit the costume. This handover prompted the second shift, towards more explicit scaffolding. The inside-out design methodology turns around participants' tendency to talk an encounter through before 'performing' it, so that relationships grow from within bodily experience, and in 2025 the HRX attunement protocol gave their attuning a dedicated structure. The methodology presented here is that of our two most recent workshops.[11]

[10] The five workshops were held at the University of Applied Arts Vienna (VIE'23, half day); at ISEA 2024, Brisbane (ISEA'24, half day); at OzCHI 2024, Brisbane (OzCHI'24, full day); at the Centre for Transformative Media Technologies, Swinburne University of Technology, Melbourne, with members of local dance and dance improvisation communities (MEL'25, full day); and at HRI 2025, Melbourne (HRI'25, full day). In total, the 34 participants' backgrounds span HCI, HRI, dance improvisation, robotics, architecture, social science, experimental art and design.

Workshop development and performance-making have always gone hand in hand; where possible, the performance works were deliberately staged in tandem with the HRX Theatre or directly integrated into it, and also opened their stages to audiences.[12] *Dancing with the Nonhuman* invited audiences into its intro and outro stages (Section 2.2; Gemeinboeck and Saunders 2023; Gemeinboeck 2026), and in *Playworld*, the final scene of *Alloyed Bodies [BNE-3-3-1]*, performers became facilitators, welcoming audiences into the hybrid playground to touch the robot, feel its motor vibrations or step inside the costumes (Gemeinboeck et al. 2026).[13] Bringing together PBM and HRX performance-making with experience-centred design (Wright and McCarthy 2010), the HRX Theatre turns this playful participation into an embodied prototyping methodology for designing-with abstract, machinelike artefacts.

## 3.2 Transcorporeal perspective-taking: from kinaesthetic awareness to more-than-human prototyping

Each stage builds embodied capacity for the next to draw on (Figure 6), with movement's generative capacity to attune us to our own bodies, to other bodies and to the environment scaffolding every activity (Gemeinboeck et al. 2026).

### *Stage 1. Kinaesthetic awareness*

Workshops open with a brief body-scan meditation, after which participants create a personal Relational Body Map, which sets the contour of a human body beside the outline of a cube (Figure 8), allowing them to map their own bodily state as well as their felt sense of relating to an artefact (Gemeinboeck et al. 2026). With the cube costumes still resting at the edges of the room like objects, the map helps participants register and visually explore their bodily state and a first impression of the artefact. Filled in again at the close, it prompts them to re-explore their bodily state and felt sense of connection with the artefact (Section 4.1).

The movement journey then begins with warm-ups that gradually widen participants' bodily sensitivity to other bodies and their surrounds. Tapping, gentle self-pressure and shaking wake up the body's sensations and its relation to gravity, before guided imagery invites participants to explore how speed, space, weight and flow change the way they traverse the room. Attention then turns outward, as participants are invited to take up a quality of another person's movement, a rhythm or a speed, and answer it, and select a detail in the space, such as a light fitting, a cable or a fire extinguisher, and respond to it in movement. Attunement thus already reaches beyond the human before participants have met the artefacts.

[11] MEL'25 and HRI'25 were run by the same facilitation team, led by Petra Gemeinboeck with Audrey Rochette, Rob Saunders, Steph Hutchison, Kristina Mah and Anne O'Keeffe. We give a full account of its final structure and note differences between workshops only where they bear on the method.

[12] We planned the HRX Theatre alongside our first performance development, from 2022 onwards, and co-organised the first workshop (VIE'23) with the Vienna performance of *Dancing with the Nonhuman [VIE-2-2-1]*, and the second (ISEA'24) with the premiere of *Alloyed Bodies [BNE-3-3-1]* at ISEA 2024.

[13] MML's focus on sharing its approach with people without dance training predates the HRX Theatre. In 2018, we ran four PBM workshops with 60 school children aged 8 to 10 at the Games and Performing Arts Festival, The Exchange Gallery, Penzance, and at AMATA, Falmouth University, UK (Gemeinboeck and Saunders 2022b). On 10 December 2022, a matinee of *Dancing with the Nonhuman [SYD-2-2-1]* at the Tin Sheds Gallery, University of Sydney, was followed by a box-robot costume-making workshop for children and their families (SHErobots exhibition, https://www.sydney.edu.au/architecture/about/tin-sheds-gallery/past-exhibitions/she-robots-tool-toy-companion.html).

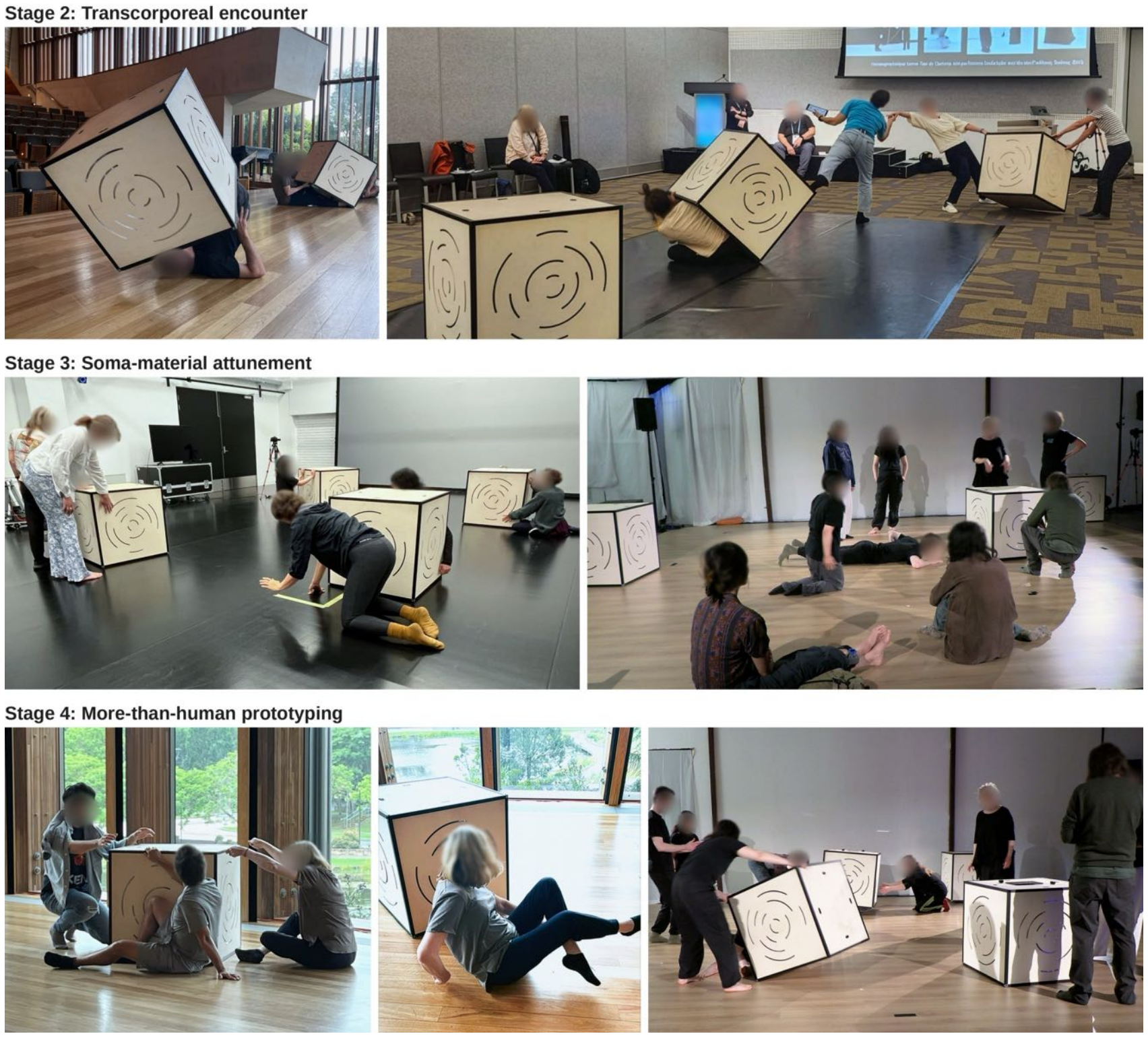

Figure 6. HRX Theatre workshops, 2024–2025. Stages 2 to 4. Photos: P. Gemeinboeck.

### *Stage 2. Transcorporeal encounter*

Stage 2 opens with gentle partner work from contact improvisation to develop a sensitivity to forces, weight and spatial relations in the intercorporeal coupling between human bodies (Section 2.4), letting meaning emerge through movement and touch rather than visual cues or familiar social signals. Participants' first bodily encounter with the cubes then takes the form of an improvisational game, 'by, through, around', played first with a human partner. Moving by their partner (alongside), through their negative space (partially inhabiting it) and around their perimeter, participants practise contact and spatial attention without either being named, before exploring the same three modes with the cube costumes. The exercise renders our proposition experiential rather than explaining it, letting participants discover in moving that relations with robots take shape in situated encounters, in how bodies move, hesitate, adjust, support, resist, orient themselves, share space, and respond to the changing possibilities of a particular material configuration. Even a foot slid partly under the cube's rim counts as moving through it, and participants begin to sense the difference between moving a thing and moving with it. The move from human partner to cube is where transcorporeal perspective-taking first becomes tangible, as the intercorporeal sensitivity built so far meets a body that is neither a lived body nor simply an instrument (Section 2.4).

From the start, facilitators emphasise the interplay between moving and listening, between responding to the cube and perceiving its qualities and changes, and between moving oneself and witnessing others move. This oscillation becomes a design resource in Stage 4, where participants move between inhabiting the cube and witnessing from outside. Stage 2 thus opens the cube to participants as a co-performer capable of reciprocal exchange rather than inert matter (Gemeinboeck et al. 2026).

### *Stage 3. Soma-material attunement*

In our two most recent workshops, the afternoon session opened with *Alloyed Bodies [MEL-1-1-1]* (Section 2.3; Figure 7), where participants also meet the Cube Performer. This 15-minute human–robot performance lets participants experience the relationship between the cube costume and cube robot and makes tangible what sustained attunement between very different embodiments can generate, seeding their own explorations without offering a template to replicate.

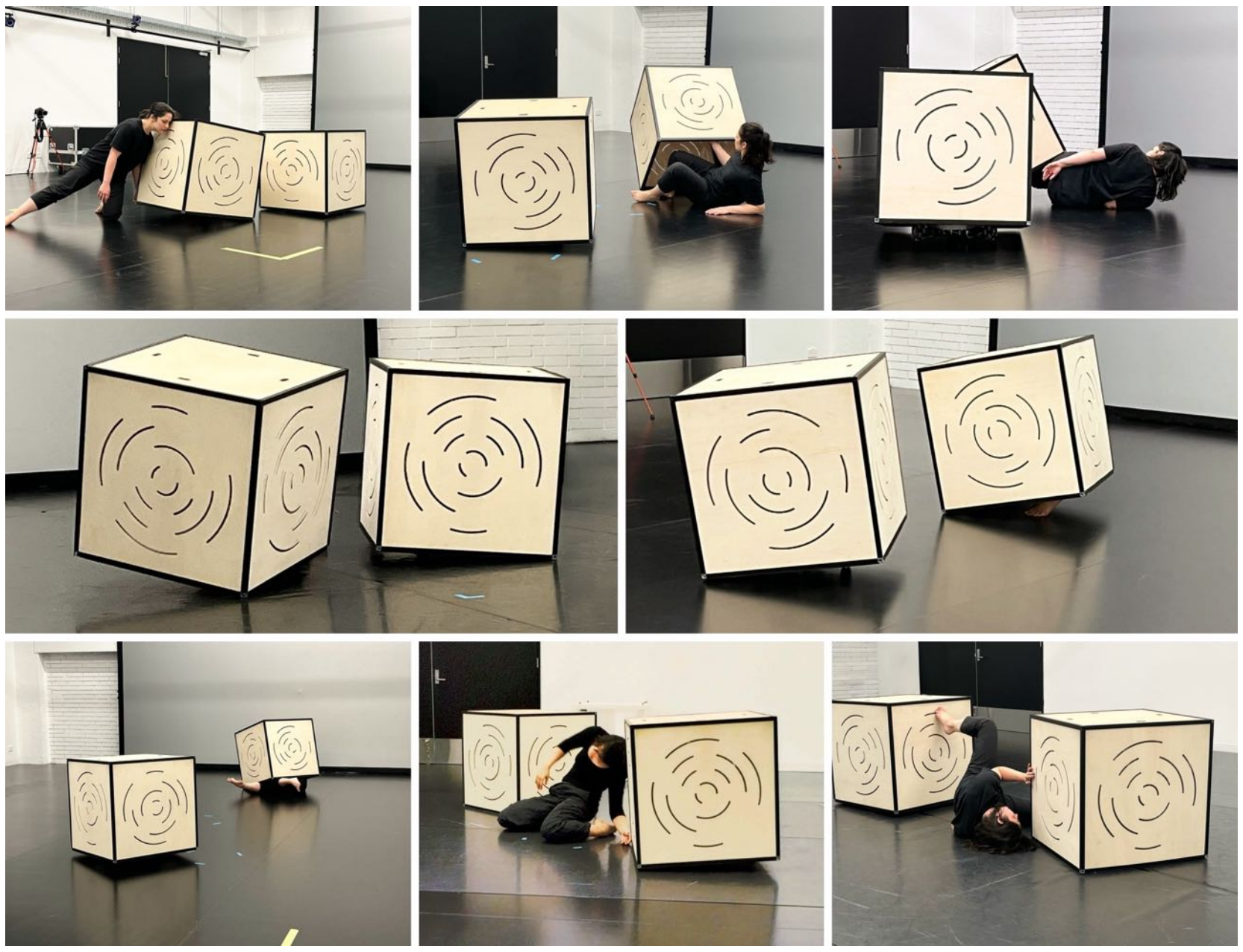

Figure 7. *Alloyed Bodies [MEL-1-1-1]*, with Audrey Rochette, Melbourne, 2025. *Threshold* (top), *ConCurrent* (middle), *Tentacular* and *KuddelMuddel* (bottom). Photos: P. Gemeinboeck.

The performance opens with Threshold, which situates and materialises the attunement at the beginning of an encounter. As we witness Audrey approaching her cube costume, her attending, leaning and touching slowly calibrate the contact, distance, orientation and weight between her body and the cube. The encounter is genuine, not performed, as she renews her attention each time, trying "to notice little details that I haven't seen before, even though I've seen the cube many times," so as "to really let its imprint enter me".[14] She playfully explores possible openings to merge with the cube, before sliding beneath its rim to fully inhabit it (see Section 2.3.1, ConCurrent).

At the end of the performance, we guide participants into soma-material attunement using the HRX attunement protocol, a coachable structure of the bodily listening practice that our performers have developed to prepare for their attentive, sensorial encounters with the other-than-human (Gemeinboeck et al. 2026).[15] We introduced the term soma-material to hold together the somatic, participants' felt bodily experience, and the material, the artefact's own capacities to participate, so that, like bodying-thinging, it attends to how human soma and artefact affect each other in the transcorporeal encounter (Gemeinboeck et al. 2026). Inviting participants into the kind of attention and play that performers bring to the costume each time they approach it, the protocol unfolds in four steps:

1. Somatic anchoring grounds the body through awareness of internal sensations before participants open their senses to environmental stimuli.[16]
2. Cultivating more-than-human curiosity guides participants' exploration as they attend to the cube's texture, sound and shape, remaining playful and resisting habitual responses, and letting the cube touch them rather than touching the cube.
3. Following the invitation of emerging micro-affordances asks participants to acknowledge what emerges and follow these micro-openings.[17]
4. Embracing the unknown as a prerequisite for becoming-with or becoming-hybrid keeps participants oriented towards emergence, where resonant relations open up, rather than seeking to control or instrumentalise the relationship.[18]

[14] Audrey Rochette, recorded account of the HRX attunement protocol, February 2025 (unpublished).

[15] The protocol was co-developed by the first two authors for the MEL'25 and HRI'25 workshops.

Opening up the productive indeterminacy of more-than-human relationships (Gemeinboeck et al. 2026), soma-material attunement turns 'Sitting with a box' into a carefully scaffolded encounter, in which the cube's weight, scale, openings, surfaces, friction, balance, enclosure and resistance shape what participants can perceive, do and make meaning with (Section 2.4). Transcorporeal attunement grows through the bodily listening the protocol cultivates, and with it empathy begins to take shape. One participant recalled approaching the box and bending down with their face next to it: "I thought it might have something to say. I started to listen" (P6, ISEA'24). As the fourth step unfolds, participants may notice the cube affecting them as much as they affect it, an undoing and redoing of bodies that remains reciprocal yet asymmetrical, and always partial (Section 2.4; Gemeinboeck et al. 2026; see also Despret 2013). Moving with the cube, sensing where it supports or resists them and how it pivots and teeters, participants come to know a relation as a capacity to notice and respond differently. An edge becomes a point of leverage or a hinge, an opening invites them to extend into it, weight asks to be shared or balanced, and a shifting configuration prompts them to reorient. When does extending the cube shift to the cube extending you?

*Alloyed Bodies [MEL-1-1-1]* pushes this bodying-thinging, in which body and cube extend each other, to its limit in Tentacular and KuddelMuddel, the scenes following ConCurrent. In Tentacular, we witness Audrey's legs unfurl from the cubic shell, appearing as organic extensions of a cubic body rather than human appendages. Audrey then grows out of the cube and, in KuddelMuddel, begins to mingle with both cubes, which creates a viscous, shape-shifting organism, undoing and redoing both bodies and things through attaching and detaching limbs and edges without resolving their differences (Gemeinboeck et al. 2026; see also Despret 2013). One participant recalled the perceptual shift this produced: "It looked like Audrey, the cube and the robot cube were really one. Briefly I even saw Audrey's body plan dissolve…. Top/bottom, Back/front, Left/right, kind of dissolved, albeit only momentarily" (P11, HRI'25). Witnessing a succession of body–cube configurations, participants experience how bodily attention, artefact morphology, resistance, timing, spatial composition and technical contingency all participate in the encounter and its unfolding body–thing transformation.[19]

---

[16] Video excerpt of HRX attunement protocol (somatic anchoring and attending to the artefact's materiality), performed by Audrey Rochette, co-directed by Petra Gemeinboeck, Melbourne, February 2025: https://youtu.be/0R1xjI8Ktk8.

[17] Video excerpt of HRX attunement protocol (playfulness with the artefact and following micro-openings), from the same performance: https://youtu.be/HfdJZuG6wXI.

[18] Video excerpt of HRX attunement protocol (becoming-hybrid), from the same performance: https://youtu.be/ltfQ69Ze8Ac.

[19] In earlier workshops, participants could engage with the Cube Performer after the performance of *Dancing with the Nonhuman* (outro scene) or *Alloyed Bodies* (*Playworld* scene) (Gemeinboeck et al. 2026).

After the attunement protocol and before developing their own relationships, participants are introduced to some basic PBM skills, taken up from PBM's embodied attunement stage (Section 2.3.1). We share these as embodied tips and tricks, possibilities to try out rather than a method to master, so that participants can explore how they themselves want to couple with the artefact. They discover how anchoring their feet, pressing hands against the walls, or lying on their back with feet braced in two corners lets them move-with the costume, adapting these strategies to their own bodies and preferences. Audrey's couplings presented in the PBM dataset draw on these same skills (Sections 2.3.1, 2.3.2 and 5.1).

### *Stage 4. More-than-human prototyping*

Soma-material attunement leads into the core activity, as transcorporeal perspective-taking grows into embodied role-play through which groups develop, explore and enact more-than-human relationships,[20] shifting the programme from a guided to a collaborative, exploratory process (Gemeinboeck et al. 2026). Groups of two to four take up techniques from both PBM and RBM to open up a speculative space, while we scaffold their embodied process to unfold from the inside out, designing-with what emerges rather than pursuing a predefined goal. Mirroring our performance-making process (Section 2.2), the inside-out design methodology establishes continuous feedback loops between embodied exploration, emerging relations, meaning-making and reflection on the wider sociomaterial context. The relationships groups develop may range from the everyday to the speculative, as long as the artefact is not reduced to a mere instrument. To support participants in 'thinking outside the box' (with a box), working with their experiences as design material and listening to how they resonate with them, we structure the process through four lenses, Embodiment, Emergence, Expansion and Embedment, that in practice become four design phases.

**Embodiment.** Groups take up the artefact's perspective by moving-with the costumes and exploring how human and nonhuman affordances shape each other in this sometimes intimate exchange (Gemeinboeck et al. 2026). What does it mean to coordinate with a body whose centre, surfaces, reach and modes of movement differ radically from one's own? The costume's material specificity prompts questions that verbal speculation alone can miss. Importantly, inhabiting the artefact is an invitation that participants only follow if they are comfortable with it.[21] Participants' ways of exploring and coupling with the artefact vary widely.[22] Commonly they curiously probe its edges and partial extensions, slipping it over the upper body or dragging it like a shell. Gradually they notice that these couplings also transform the artefact, which reveals more of itself as they come to relate to it transcorporeally. As one participant observed, "a kinaesthetic awareness developed quite quickly which resulted in an ease of being able to explore the physics / balance / different planes of the box" (P25, MEL'25). Occasionally, participants inhabit the costume instantly. One participant found it "surprising how warm it felt inside (not the heat warmth)" (P13, OzCHI'24). In their groups, participants share their entangled experience from inside and the hybrid dynamics they witness from outside, with the interplay of moving and listening from Stage 2 now guiding their exchange.

**Emergence.** Emergence asks groups to attend carefully to, and share, the patterns, configurations and meanings emerging from these explorations, and how these affect their bodies, their perception of their surrounds and of one another (Gemeinboeck et al. 2026). What emerges is often a movement figure, not a storyline, such as a cube finding its balance on a corner between two bodies, or a cube and four bodies collaborating to generate a spiral formation (Section 4.3). From these figures, participants begin to identify emergent meanings, sometimes in awkward or fragile configurations that we encourage them to lean into and explore deeper (Section 2.4). Throughout, the cube's machinic difference works as a generative resource, inviting participants to encounter an embodiment with its own spatial capacities, constraints, dynamics and modes of participation.

[20] Earlier workshop papers sometimes referred to this improvised relation-making or speculative situations as scenario-making or scenario development (Gemeinboeck et al. 2024, 2025, 2026: 26).

[21] The participant information statement frames the workshop as "a safe and creative environment for movement explorations and relational experiences", in which participants are free "to choose how much or how little [they] would like to engage" (Gemeinboeck, Participant Information Statement, Human–Robot Experience (HRX) Workshop, 2024, unpublished). We emphasised this in every workshop. Every participant was happy to explore the coupling proposition; on average, about a third were less comfortable or less curious about inhabiting the artefact and preferred to contribute from outside.

[22] In our experience, participants' background, and whether they are used to bodily exploration, makes some difference; those with movement improvisation experience, though not necessarily dance expertise, arrived more readily at more radical more-than-human alliances, if not exclusively (Gemeinboeck et al. 2026).

**Expansion.** Expansion probes deeper into the emerging relations and the possibilities they open for resonating and social meaning-making with machinelike artefacts. Word prompts such as Negotiate, Synchronise, Collaborate, Resonate or Radiate, Amplify, Converge and Stretch provoke movement experiments and reflective group discussion (Gemeinboeck et al. 2026), mirroring our elastic choreographic scores (Section 2.2) in orienting attention without dictating outcomes and inviting connectedness that works with difference rather than sameness.

From ISEA'24 onwards, we introduced sound to situate these encounters within (potentially) shifting sonic atmospheres. At MEL'25 and HRI'25, groups could also work with an interactive soundscape generated by the costume's own movement (Gemeinboeck et al. 2026).[23] Its sonic milieus, composed for *Alloyed Bodies*,[24] generate "crisp tectonic pulses, resonant currents, sonic tendrils, knottings, and whispers" (Gemeinboeck and Saunders 2025) in response to the artefact's movement dynamics. Participants thus shape the soundscape moving-with the cube like an instrument, and the evolving sounds in turn shape their movement, setting up a feedback loop that offers playful scaffolding, particularly for those less familiar with movement creation. Since we found that teams were more creative when not distracted by additional interfaces during their early embodied discoveries (Gemeinboeck et al. 2026), sound joins the process only in the Expansion phase, once relations have begun to take shape. A majority of participants included a soundscape in their relation-making, either to serve as a sonic mood map or atmosphere to embed their relationship in, or to amplify or accompany the artefact's movements and gestures, as in *Alloyed Bodies* (Gemeinboeck et al. 2026).

**Embedment.** Embedment serves as a speculative lens on how these relationships could transform real or fictive spaces, communities, cultures and social contexts. Word prompts such as Participate, Intervene, Catalyse, Provoke, Connect and Mediate invite groups to consider how a human–machine relationship might integrate into or disrupt broader social ecosystems. In our first workshop, for instance, a group explored how a cube might guide people with vision impairment through its movement dynamics. Two participants, eyes closed and hands placed on opposite edges, closely followed the delicate movements of a cube inhabited by a performer, as it gently swayed from side to side, slowed, tilted left and carefully pivoted, enacting navigation and signalling capabilities through nuanced motion patterns. In the full-day workshops, we also introduced low-fidelity materials that let groups modify their costumes with design features that had emerged through embodied prototyping (Gemeinboeck et al. 2026).

In the final stage, each group shares and enacts its speculative, more-than-human relationship for everyone else. In the discussion that follows, groups and facilitators ask questions and convey what an enactment evoked in them, with more abstract relationships drawing them into meaning that was enacted and felt rather than decoded. Where a group's enactment was more narrative, the response could turn into a guessing game about the social situation depicted. Across all workshops, relationships ranged from already known roles, such as an oracle (ISEA'24), to mediating roles, where the cube's dynamics shaped the relation between people (HRI'25, Section 4), to more narrative approaches, such as a group encountering an alien creature-thing in the wild and exploring its language (OzCHI'24), to more abstract constellations, invented and emerging in the encounter, that explore how movement can generate relational meanings (OzCHI'24 and MEL'25, Section

[23] At ISEA'24 and OzCHI'24, groups assembled their own soundscapes from ambient sound apps on handheld devices, which one group member changed live during the enactment. At MEL'25 and HRI'25, an iPad mounted on the cube fed accelerometer data via the Mira App into a MaxMSP patch.

[24] Adam Nash's generative soundscape, driven live by the Cube Performer's movement, acts as an additional nonhuman performer in both *Alloyed Bodies [BNE-3-3-1]* and *[MEL-1-1-1]* (Gemeinboeck et al. 2026).

4.3). Notably, the introduction of the inside-out design phases from OzCHI'24 onwards fostered significantly more more-than-human relational imaginaries, driven by transcorporeal empathy rather than projection and turning away from familiar ones like a robot pet (ISEA'24). A second Relational Body Map and brief questionnaire then close the workshop, capturing participants' final reflection on their embodied journey and any shift in perspective. Across these stages, the goal is not to arrive at one correct interpretation of the artefact but to broaden our perception of it and our skills to design-with it.

# 4 MAPPING THE PARTICIPANTS' JOURNEY

The HRX Theatre invites participants to discover with their own bodies what an abstract, machinelike artefact can become in motion (Section 3). This section follows how that discovery unfolded across the five workshops, tracing participants' journeys from first encounter to relation-making. Section 4.1 introduces how participants articulated their journey and how we mapped their responses. Section 4.2 traces the patterns that emerged across all five workshops, and Section 4.3 follows five groups through their relational prototyping experience.

## 4.1 Relational Body Maps and feedback questionnaires

The five workshops served as a material playground to develop the HRX Theatre, each responding to what we had observed in the one before and differing in length, schedule and context, from university settings to international conferences (Section 3.1).[25] We did not set out to analyse or measure participants' responses, and our mapping of them is not offered as a user study. We share participants' responses and our interpretation of them to understand their experiences across backgrounds and workshop contexts and to trace their transformational journey.

Participants reflect throughout the workshop, in movement, in conversation and on paper (Section 3.2). We draw on three kinds of material from these moments, the Relational Body Maps, a brief questionnaire completed at the close, and recordings of their prototyping, relational enactments and discussions, which inform the group trajectories in Section 4.3.

The Relational Body Map, a novel attunement tool we developed for the HRX Theatre, prompts and frames participants' first and last reflection. Body maps are creative tools that use the outline of a body to visually express and explore one's inner world of sensations, feelings and experiences, commonly used in soma-based design (Cochrane et al. 2022). Our Relational Body Map extends this tool to other-than-human embodiments, placing the outline of a cube beside the contour of a human body (Section 3.2; Figure 8) and thus extending somaesthetic awareness into the more-than-human realm (see Alaimo 2010). The two outlines make tangible the often invisible dynamics of connection unfolding between body and thing, their bodying-thinging (Section 2.3.3), letting participants map their felt sense of resonating with the artefact (Gemeinboeck et al. 2026) and opening a path for cultivating and expressing embodied empathy with it.

Three printed word lists frame the map, offering words for one's bodily state beside the body (e.g. stiff, warm, heavy), for the artefact beside the cube contour (e.g. strange, organic, machinic) and for the relation between the two (e.g. detached, fluid, collaborative). Participants circled and underlined words, drew onto and between the outlines or extended them, and added words of their own. The first map establishes a baseline (Gemeinboeck et al. 2026), and the final map invites participants to revisit it and capture any shifts or insights they noticed in their connection with the artefact.

A brief questionnaire, completed together with the final map, asks participants to look back over the day.[26] Its six open questions move from first impressions of the artefact, through moments of connection or resonance and how their feelings or impressions towards the artefacts changed during relation-making, to how they felt about their own bodily movements playing a role in shaping an empathic connection, whether that connection changed, and what made empathising with the artefacts difficult. We read the journey's shape from the patterns shared across all five workshops (Section 4.2).

[25] All 34 participants gave written consent, under ethics approval from the Swinburne University Human Research Ethics Committee.

[26] The questionnaire also invites participants to say if a question does not seem relevant to them.

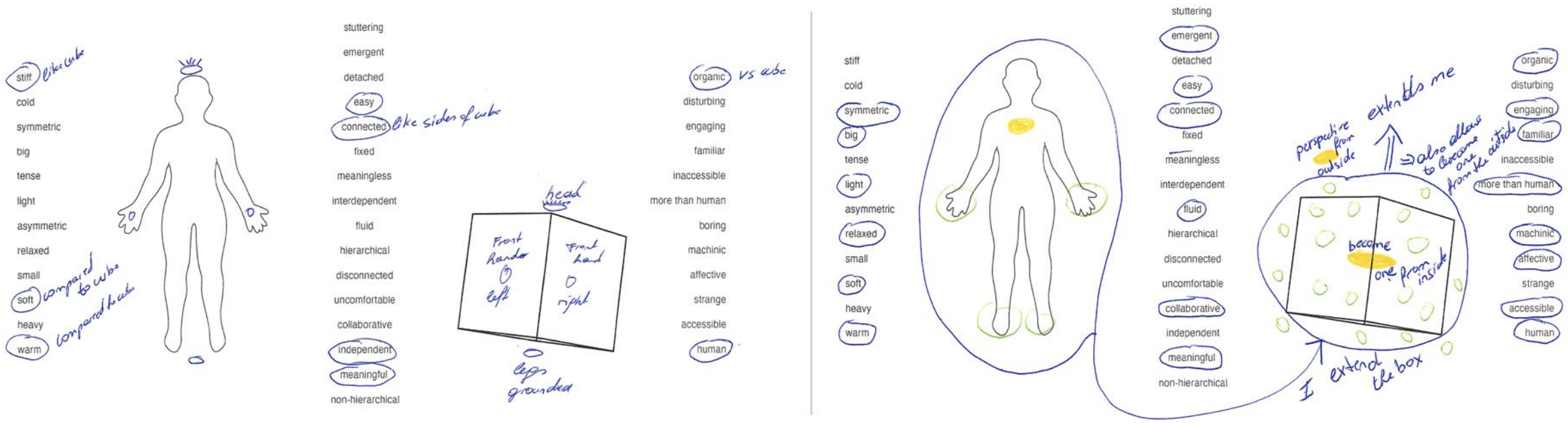

Figure 8. One participant's Relational Body Map (OzCHI'24), on arrival (left) and at the close (right) of the workshop.

To interpret participants' responses, two researchers first coded them independently, one tracing broad patterns across the workshops and the other coding inductively at three levels of abstraction, with both arriving at closely converging categories.[27] We then grouped these categories into five themes, which conceptually frame the patterns emerging across all five workshops (Gemeinboeck et al. 2026).

## 4.2 Five themes: from first encounter to more-than-human collaboration

The five themes, Alien Attraction, Material Invitation, Kinetic Co-Becoming, Transcorporeal Resonance and Relational Porosity, trace whether and how participants resonated with the artefacts through their embodied engagement (Gemeinboeck et al. 2026).[28] Both their questionnaire answers and Relational Body Maps consistently show a shift in how participants perceived the abstract artefacts, revealing how they moved beyond instrumental approaches to develop transcorporeal connections. Having felt "the box as an object in the beginning" and growing "more and more comfortable inside as activity goes", one participant commented that "in the end, I don't feel I was manipulating an object anymore, but more I feel that the box was moving with me" (P20, OzCHI'24).[29] On the maps, words of distance such as disconnected, detached and inaccessible gave way to collaborative and connected by the close of the workshop (Figure 9).[30] Following participants' words through these five themes, we explore how widely the journey is shared and how transcorporeal perspective-taking unfolds (Section 2.4).

---

[27] Participants wrote 198 responses, which we divided into 261 segments wherever a response held more than one distinct experience. We assigned each segment to a theme by what it says, not by the question it answered. Since the workshops differed in length, schedule and context, we report proportions and do not compare workshops by their counts. Quotes carry participant codes, with pseudonyms added for the five groups in Section 4.3. We do not publish participants' responses as a dataset.

[28] This section draws on and extends the thematic mapping first reported in Gemeinboeck et al. (2026: Section 4), adding further participant accounts, the Relational Body Maps and a view across the five workshops.

[29] Only the first question, on participants' initial impression, is tied to a moment in the day. Where we link first impressions to later answers, we follow the change in participants' own words.

[30] We counted the printed words each participant marked on their first and final map, whether circled, underlined or written out, for 32 of the 34 participants. Two ISEA'24 participants are not included, one having had to leave early and left the final map blank, the other having only included their own words on both maps. Of the 32, 20 marked at least one word of distance on arrival (strange, disconnected, detached, inaccessible, meaningless, uncomfortable or disturbing), and 16 of them marked none at the close. All 20 chose at least one word of closeness for the relation at the close. Disconnected, inaccessible and detached, marked by eight, seven and six participants on arrival, disappear from the final maps, as collaborative rises from 3 participants to 18 and connected from 3 to 17. Participants' words for the artefact changed too, organic rising from 6 participants to 16 and more than human from 2 to 11, while human stayed low, chosen by 3 on arrival and 4 at the close. Participants marked more words at the close (173) than on arrival (102).

**Alien Attraction.** This theme captures participants' first impressions of the costumes before moving with them, when the artefacts' otherness generated detachment, curiosity or both at once, as for a participant who "was drawn to it" although "it seemed strange and alien" (P8, HRI'25). Some first impressions were flat, "Just cube. I could not feel anything" (P4, ISEA'24), "Initially I felt rather indifferent to the cubes" (P28, MEL'25), or met "an unknown entity that I couldn't relate to" (P33, VIE'23). Others felt drawn in, "I was drawn to it" (P16, OzCHI'24), "I thought it was a bit ominous, intriguing" (P27, MEL'25) or "I felt curious about these objects" (P5, ISEA'24), and another saw "just a box. But a box with potential" (P9, HRI'25). This initial alienation created necessary openings for embodied attunement, establishing difference "with potential" rather than relying on sameness.

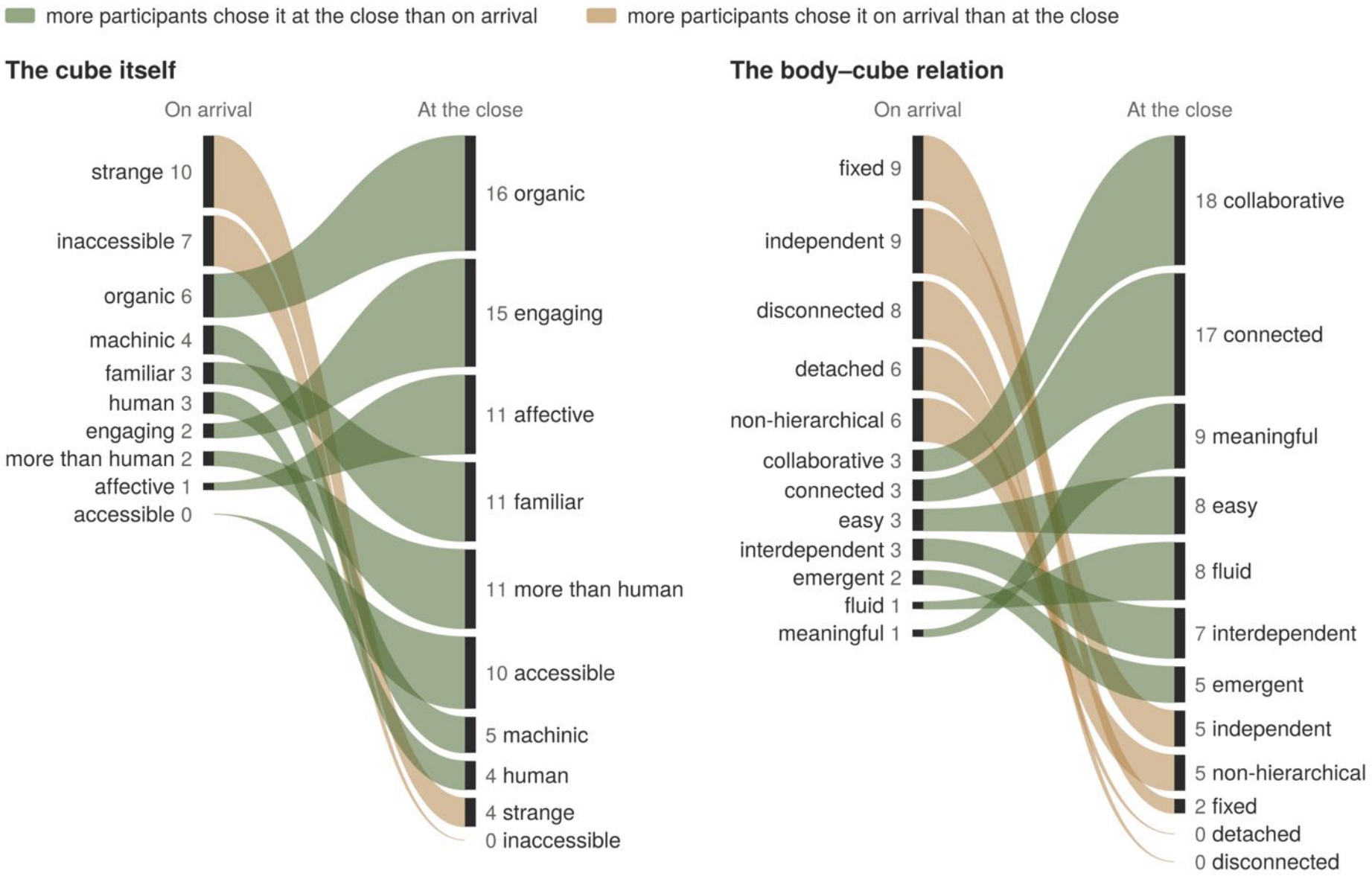

Figure 9. Words marked on the Relational Body Maps (32 participants; words marked by four or more). Green: marked more at the close; ochre: more on arrival.

**Material Invitation.** Material Invitation identifies how the artefacts' aesthetic-material qualities mobilised connection through sensory engagement. At the very start of their encounter, participants' senses begin to attune to the other-than-human embodiment, attending to its qualities and listening bodily to how the artefact touches them in return, a sensitivity deepened later with the attunement protocol (Section 3.2). "The blonde wooden panels looked warm + inviting. This was extenuated by the organic swirls" (P23, MEL'25). "I noticed my energy being drawn into the cube as though to try and understand its inner nature" (P26, MEL'25). While one participant "felt drawn to the artefacts, but more as 'art gallery' - objects rather than artefacts I would interact with" (P30, VIE'23), another already felt a bodily invitation: "I was interested in the edges and extending them with my body" (P14, OzCHI'24). Material aesthetics thus opens crucial entry points, inviting sustained tactile encounters in which connection begins. The participant who had first seen "Just cube" wrote that "When I moved around and touched the cube. I could feel a kind of connection" (P4, ISEA'24).

**Kinetic Co-Becoming.** When participants began to move with the cubes, their explorations grew increasingly collaborative. Connections are made as soon as participants move with the artefacts, and grow once they notice movement becoming reciprocal. For the participant who had first seen "'art gallery' - objects", "[i]t was very nice to collaboratively discover what it could be. We were making up different relations and through that the artefact felt more accessible" (P30, VIE'23).[31] Movement thus emerged as a generative force mobilising participants' empathy towards the artefacts, as they experienced them shifting from passive objects to co-participants in the unfolding relationship. "Without thinking", one participant "began with full body movements using legs to mirror the edges and changing shape in space as it moved. Gently stroking the top of the box initiated a further connection" (P14, OzCHI'24). Moving-with the artefact also propelled participants' sense of becoming-hybrid, "[a]t the last scenario, I felt like the cube and me as one dancer" (P16, OzCHI'24). "Initially I thought it needs to 'serve' me, then I realized that I want/can take the artefact into consideration. Two bodies in space, not just one" (P33, VIE'23). For another participant, "Touch and reaching, moving towards says something about my openness and curiosity towards the artefacts. When embodied, the unpredictability of answers in my conversations/questions generated more empathy" (P6, ISEA'24).

**Transcorporeal Resonance.** Transcorporeal Resonance represents the deepest level of perceptual transformation, felt as a shift in the boundary between body and artefact, demonstrating how exploring, embodying and coupling with the cube's material-spatial affordances serves as the primary site for participants' transcorporeal perspective-taking. One participant "felt a deep connection with the artefact when I began to let myself see through its 'eyes'", and named as the day's primary change "realising I could be amazed by the artefact's perspective" (P26, MEL'25). Reflecting on her own group's enactment, another participant wrote, "I forget there was someone in [the] box!!" (P18, OzCHI'24), and a third felt the cube to be "my dancing partner or a collaborator rather than a prop or merely a box with no sense or emotion" (P19, OzCHI'24). Importantly, resonating with the artefact did not require it to become like them. For one participant, "my kinaesthetic sense attuned/connected to the otherness, a feeling of contentment, a certain playfulness … I was content to connect. I was curious" (P23, MEL'25), and another found "I can rely on it. I don't have to 'pretend' (to be something/someone else)" (P34, VIE'23). Embodied perspective-taking thus opened new ways of relating to nonhuman entities and expanded participants' notion of empathy, enacting relational capacities that can generate lasting transformation (see The Offering, Section 4.3).[32] Participants' accounts also show that transcorporeal resonance is not a symmetrical, linear process. "… empathy and connection was not constant. Who is actuating who?" (P6, ISEA'24). "I moved between empathetic feelings of heartbeat or seeing through the box's 'eyes' to feeling like it was an interesting prop" (P25, MEL'25). This oscillating move is reminiscent of Haraway's dance of embodied communication (Section 2.1), "the flow of entangled, meaningful bodies in time … whether both partners move in harmony or are painfully out of synch or something else altogether" (2008: 26). Moving in and out of synch thus belongs to the dance of designing-with and carries it further (Gemeinboeck 2022: 44). One participant's "awkward and unsure disposition, full of hesitation and second guessing" was "also something that lead the process in different directions. E.g., I don't think I would have placed the cube on my rib cage and breathed to move it up and down" (P11, HRI'25). Transcorporeal prototyping thus unfolds as an iterative yet non-linear and at times vulnerable process, a relation found, lost and found again in the making.

**Relational Porosity.** Relational Porosity emphasises the role of social scaffolding in amplifying participants' awareness of ongoing transformation, challenging rigid subject-object boundaries when participants connect with somebody outside while embodying the artefact (inside-out), "… one moment I incidentally made eye contact with [P14] through observation hole … there's a shocking moment that I don't feel it was 'me' who is looking into [P14]'s eyes" (P20, OzCHI'24); or they engage with somebody else's coupling (outside-in), "I felt connection when I saw the affection between human and the box as third person watching" (P12, OzCHI'24). Witnessing performers move with the cubes opened this path from the first workshop to the fifth, from "When I saw the performer's feet this feeling changed" (P33, VIE'23) to "Audrey's performance resonated strongly evoking very personal narratives of loss and separation" (P8, HRI'25). These moments reveal how social scaffolding, encountering the artefact in collaborative contexts, catalyses both recognising one's own transcorporeal transformation and attending to one's empathic connection with the artefact, facilitated through the oscillation between inhabiting and witnessing in Stage 4 (Section 3.2).

[31] Kinetic Co-Becoming appears in the answers of 31 of the 34 participants and in every workshop.

[32] Transcorporeal Resonance appears in the answers of 33 of the 34 participants, a count that rests in part on the two questions asking whether participants' impressions changed during relation-making and whether their empathic connection changed. It makes up 70% of the segments answering the latter, from 23 of the 33 participants who answered it. Three participants report no change in their empathic connection, two of them because they felt connected from the start (P7, HRI'25; P17, OzCHI'24).

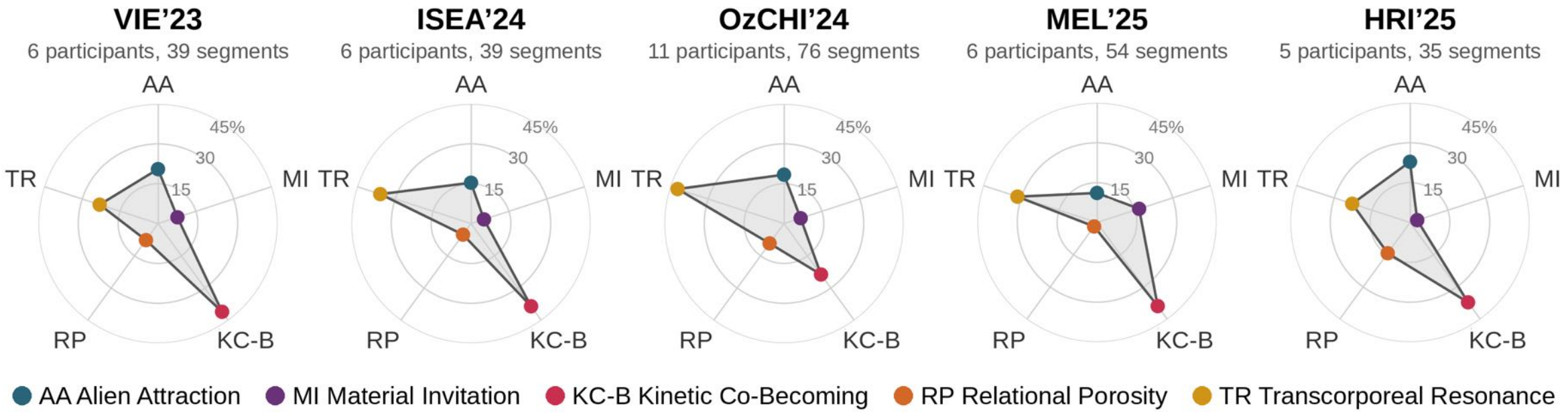

Figure 10. Theme shares by workshop (theme-assigned segments).

All five themes surface in every workshop, and Kinetic Co-Becoming and Transcorporeal Resonance together make up more than half of what participants in each workshop wrote (Figure 10). The emphasis shifts with each workshop's length, schedule and group, with Material Invitation most present at MEL'25 and Transcorporeal Resonance at OzCHI'24. Read across the five themes, participants' accounts trace a recursive rather than sequential journey,[33] in which transcorporeal attunement opens onto empathy and resonance that in turn reshape how participants attune, aligned with the HRX framework (Section 2.4).[34] Coming from participants of very different backgrounds and movement experience, these experiential accounts point towards a capacity for transcorporeal attunement that the HRX Theatre can mobilise within a day, or even a few hours, as at VIE'23 and ISEA'24 (Figure 10). They support our proposition of a more-than-human mode of prototyping, opening a more expansive and open-ended design playground for social robots.

## 4.3 Five more-than-human relationships

This section follows five groups from the three full-day workshops (Figure 11), situating their reflections in what they did with our proposition and exploring how differently groups took it up and where their approaches align across contexts. Two workshops took place at conferences, OzCHI'24 and HRI'25, and the third was hosted at our lab, MEL'25, with members of local dance improvisation communities. MEL'25 and HRI'25 incorporated our *Alloyed Bodies [MEL-1-1-1]* performance and the more formalised attunement protocol (Section 3.2).[35] In each workshop, groups had about an hour of embodied prototyping with the cube costume, following HRX attunement and improvisation exercises and before enacting their scenario for all participants to witness and reflect with (Section 3.2). Each profile names what made a group's relationship distinct before tracing the journeys of two of its members through their questionnaire answers and Relational Body Maps, alongside movement expert Anne O'Keeffe's observations on the workshop recordings.[36]

[33] Not every account follows this journey. Of the 261 segments, 18 sit outside the five themes. Two report that the journey did not take hold (P24, MEL'25; P9, HRI'25), both from participants whose groups Section 4.3 follows, and four report no change, three in the empathic connection and one in the role of their own movement. Eleven segments, from nine participants, describe how the relation depended on where or how they met the artefact, from outside rather than inside it, as a guide or witness, as a functional object or infrastructure, under a scenario's demands or within its sonic surround. We excluded one answer as it responded to a different exercise.

[34] Accounts of resonance make up 43% of the segments answering the question about moments of connection or resonance, from 15 of the 34 participants in four of the five workshops, and 42% of those answering how participants' impressions changed during relation-making. Since the first of these questions offers the word "resonance", we assigned segments by what they describe, a felt shift in the boundary between body and artefact, and only two of these fifteen participants use the word. Moving-with makes up 46% of the answers on moments of connection, and Kinetic Co-Becoming in turn appears in the answers of 16 participants to the two questions about change.

[35] For organisational reasons, we could not bring the Cube Performer to the OzCHI'24 location, the only workshop without direct access to our cube robot.

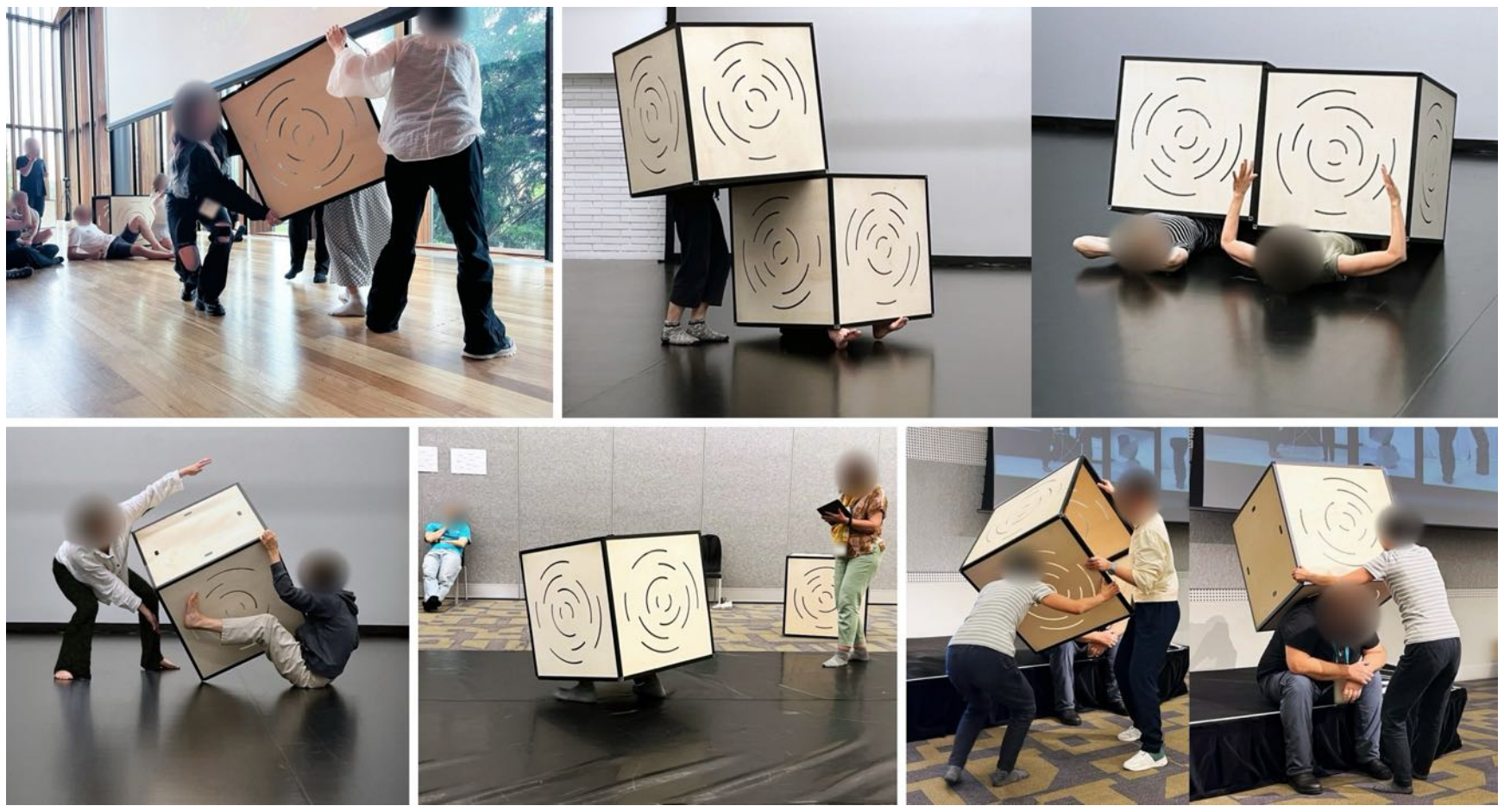

Figure 11. Five more-than-human relationships. Top, *Spiral Growth* (OzCHI'24) and *Cube Duet* (MEL'25). Bottom, *Geometric Trialogue* (MEL'25), *Cube Creature* and *The Offering* (HRI'25). Photos: P. Gemeinboeck.

**Spiral Growth (OzCHI'24).** Ina (P13) and Nora (P18), whose journeys we trace here, worked with two other HCI researchers, the four meeting for the first time at the workshop (none of them were trained in dance). In the short time given to relation-making, the group developed a collaborative technique with the cube at its centre, giving rise to a spiral-like motion pattern. What distinguished this group was a transcorporeal collaboration, a movement pattern that could only take shape across several bodies, inside and outside the costume, and that served no role or purpose beyond the dynamic collaboration itself. One group member inhabited the cube and initiated the rotating movement, while the other three wrapped around the costume's outside surface, taking up the movement and introducing angles and tipping curves as they lifted it upwards. O'Keeffe saw no hierarchy in this complex collaboration, noting that "there doesn't seem to be a leader and three followers."[37] In her questionnaire, Nora "felt part of the larger whole, it was very tranquil and calming".

Ina's first map measures her body against the cube, "stiff like cube" and "soft compared to cube". During the exercises she "felt more and more connected and attuned with their affordances", and the cube she had first viewed as a tool "became an active actor as much as it allowed us to act through the cube." Her final map sets out what this felt like. "I extend the box" is written beneath the cube and "[it] extends me" above it, with "become one from inside" on the cube itself. Extending and being extended are drawn as one movement, with an arrow leading into the loop around the cube and a double arrow out of it, in line with our bodying-thinging pattern.

Nora began her journey further away, her first map circling "disconnected" and "strange" and writing "occupying space" on the cube. When inhabiting the costume herself, she "felt less human and more 'box'". During the enactment, she experienced a moment in which she lost her "sense of 'self'", noticing the change only "afterwards when we became separate again". By the end of it, the cube felt "more of a collaborative partner, although not in the sense that it has any conscious thoughts or agency", a partnership she locates in what happens in-between them.

[36] Anne O'Keeffe is a Melbourne-based choreographer and teacher who has taught movement and dance improvisation since 1983 and in 2001 founded Alchemy Dance (O'Keeffe n.d.). A choreographic consultant to the HRX project since early 2024, she co-facilitated MEL'25 and HRI'25. The observations we attribute to her in this section come from three recorded conversations in which she and the first author reviewed video recordings of the three full-day workshops in January and February 2026 (unpublished transcripts).

[37] Recorded conversation, 11 February 2026.

**Geometric Trialogue (MEL'25).** Helen (P24) and Fiona (P28), both experienced movement improvisers yet without formal dance training, worked as what both called a trio ("performer + performer + box" in Helen's words), placing the cube, as O'Keeffe observed, "at the centre of an improvisation between the two of them".[38] Their relationship revolved around the cube's strong geometric presence, playing with its weight and stability and rendering it a mediator between their two bodies. For Fiona, "[w]orking with balance + weight shifting created a sense of the interactive, the communicative, with the cube".

One constellation involved Fiona sitting on the floor, holding the cube teetering on one corner, "my body + the cube working in concert to find balance." Helen, without touching it, mimicked the cube finding and losing its balance, "playing with balance and momentum of the shape - playing with the forces." O'Keeffe saw the geometry pass between them, noting that even when Fiona was moving the cube, Helen, while remaining detached, was connected to it by "being that geometry in her body."

No other participant resisted the cube's square shape as openly as Helen, across all five workshops. Her first map pierces the cube with red arrows from all sides, "angry boring" above it and "too many squares in our world" below, and her first impression extends the aversion to "all the new buildings in this city", which "only use squares". Alone with the cube, she found it "constrictive and irritating". She still engaged curiously with the workshop's wider premise and found her way into empathy through the second step of the attunement protocol (Section 3.2). "The instruction to allow the box to touch you rather than you touching the box meant that I tapped into my empathy by imagining how I feel when touching humans."

Fiona's first map marked the cube "inert", while her second circles "connected", "interdependent" and "more than human". Her "sense of connection with the cube shifted. […] A generalised sense of friendliness or warmth towards the cube emerged." O'Keeffe noted that "in the end, out of everybody, the two of them […] got the cube dancing."

**Cube Duet (MEL'25).** Marion (P23) and Tessa (P25), both experienced dance practitioners, moved with the cubes by inhabiting them throughout their enacted encounter, the only group to develop and perform their relationship entirely from within the cubes. Often only a foot or a hand extended and withdrew again, a playful, at times whimsical exchange that O'Keeffe called "a dance of respond, move, respond, move, respond to each other."[39] In the discussion, they shared that they could barely see each other, and Tessa made sounds to reach her partner. "Initiating a 'heartbeat' in the centre of the 'circle' felt familiar + calming."

For Marion, this meant "sliding with it, rocking with it, expanding + contracting as we breathed together, teetering on a balanced point where 'anything could happen' - a moment of absolute 'not knowing' with the 2 of us - our fates intertwined." Her account foregrounds bodily attunement, "a desire to 'feel' through the senses rather than the emotions", the time it took "to allow meaning to arise within me + to listen through my skin", and embracing the unknown (see Section 3.2). Out of this bodily listening the pair invented a vertical configuration, the two cubes leaning on and supporting each other. Unlike any constellation we had seen in the workshops, it playfully melded the two cubic shapes into a third, other-than-human entity.[40]

[38] O'Keeffe's observations in this profile come from the recorded conversation of 30 January 2026.

[39] Recorded conversation, 30 January 2026.

[40] This constellation was akin to CoTopia, a motif of *Alloyed Bodies [BNE-3-3-1]* in which a cube stacked on another creates a moving vertical structure, and bodies and cubes build architecture together (Gemeinboeck et al. 2026). *Alloyed Bodies [MEL-1-1-1]* does not include this multi-performer motif, so the two participants had not witnessed this vertical relationship before.

Marion met the cube as a "creature" from the start, "monolithic" and "other worldly" on her first map, which also circles "inaccessible" and "strange". In contrast to Helen, Tessa "love[s] cubes, so did not find it challenging - just fun & interesting to explore the parameters." She learned to move-with the cube through listening. "I felt very relaxed so I could 'listen' as much as possible with all my senses. This was even more heightened when working with another box as it was difficult to see with any clarity."

**Cube Creature (HRI'25).** Lena (P7), an HCI/HRI researcher, and Aren (P8), a roboticist, grew a creature from the inside out. Apart from his first attunement exploration, Aren worked only from within the costume, inhabiting and learning to move-with it. The costume thus transformed into a "cube creature", based on what emerged from his embodied sensations and from what both perceived the cube doing, Aren from within and Lena witnessing from without. Its movement qualities were co-shaped by a soundscape of birdsong and other natural sounds, which the pair composed while developing their scenario. During the enactment, Lena activated these sounds from a tablet, using the soundscape as an instrument for embedding the creature's story. This is an example of a narrative approach to relation-making, in which a "creature" comes to life, discovers the world and dies, with Lena bowing her head to it.

Above all, this pair's work mobilised their relationship through transcorporeal empathy, emerging from both movement and sonic dynamics. O'Keeffe observed it clearly passing between the two performers and out to those watching: "There was empathy between the sounder and robot" and "There was empathy created within us for the creature that was experiencing the world and ultimately died."[41] For Aren, "Trying to communicate intentions through the cube effectively required a real connection with the cube on multiple levels (physically, emotionally)", and the cube "started to feel like a fellow collaborator and simultaneously a narrative device".

Lena's account turns on bodies and access; at first she felt "big & heavy as [she] wanted to go inside the box, but couldn't manage it." Once she could, "it started to feel that I know more about it, from outside & inside." Moving with the cube, she found kinship in shared constraint, "we were like similar companions physically 'constrained' into our physical form." Interacting with the box changed it "from a random artefact into a relational object that I have a personal connection." In his closing thoughts, Aren wrote, "The fact that humans easily form empathic connection even with an inanimate cube is fascinating."

**The Offering (HRI'25).** Vera (P9) and Karen (P10) first explored bodily attunement with the costume, inhabiting it and playing with various ways to extend it and be extended. Attention, for Karen, offered "opportunities of interaction that were feeling very natural, coming directly from the awareness, and not from thinking/planning from above." For Vera, "The artefact started to feel more 'warm' and more familiar. During the day I noticed more and more details about it and the affordances they create."

They then carried moving-with in a very different direction, generating unique human-robot configurations that physically implicated other participants, facilitators and guests. Turned over, the cube was no longer a costume but became an artefact that could attach itself to bodies, which was quite a feat, given its size and weight. This effort shaped Vera's and Karen's performance, as they lifted it over people's heads and rested it gently on their backs with such care that each offering, as they called these expansive gestures, became a collaboration between the cube and all bodies who shared its weight. Rocking with them back and forth on the floor, it cradled O'Keeffe, who leaned against it and experienced this offering as "so gentle and tender" that she could trust the artefact.[42] As Vera put it in the group discussion, "it was like all the three of us [Vera, Karen and the cube] were part of this offering", and "we could have just, like, taken it and brought it and here's the box, but we really tried."[43] While other relationships also called on trust, theirs required other people to trust their own bodies to the artefact, raising questions of touch and safety. For O'Keeffe, these turn on movement, "if we're being called to trust then what is the movement quality of the object now animated that comes to us?"

[41] Recorded conversation, 6 February 2026.
[42] Recorded conversation, 6 February 2026, also for the closing quotation.
[43] Group discussion following the enactments, HRI'25 workshop recording.

Karen, who had written "loving it" beneath the cube in her midday body map,[44] added "dangerous" to her final map, fearing that they "would drop the cube and hurt someone". Vera did not feel that she "necessarily empathised with the cube, rather the situation in which it was involved". Karen echoed this, "The connections to the cube seems to me have depended on the 'task' and the circumstances." To her, this more-than-human experience reached beyond the workshop, "I have a feeling that my world has changed: How I relate to the cubes, to other things, maybe even other people."

# 5 DISCUSSION

HRX aims to intervene in how we imagine and design our relationships with robots. The underlying premise is that a robot's social capacities are not predefined by its technical and visual 'programming' but enacted in the encounter, co-constituted by its morphology, its movement dynamics and their relational effects, as well as the staging, context and the unfolding relationship itself (Gemeinboeck and Saunders 2022b: 552, 560). In the HRX Theatre, 34 participants, so far, met an abstract, machinelike artefact that many of them first marked as strange, disconnected or inaccessible and that most came to move with as a partner and collaborator within a day or less (Section 4.2). Their accounts support our claim that the HRX Theatre renders an artefact's relational potential experiential and tangible, something to explore, play with and design-with.

The following traces how the article's contributions build on one another (Section 5.1) and situates them among puppetry, animation and participatory approaches in HRI (Section 5.2), arguing how they extend these practices and why this matters for the field, before turning to limitations and future work (Section 5.3).

## 5.1 Contributions of Human-Robot Experience (HRX)

Growing out of PBM, which established our design approach and the Cube Performer's movement language (Sections 2.3.1 and 2.3.2), HRX extended that approach with RBM through our performance-making and developed its framework and Toolbox through the HRX Theatre (Sections 2.2 to 2.4 and 3). The article's three contributions materialise designing-with, our more-than-human approach to design. Placing designers inside the encounter as it unfolds (Gemeinboeck 2021: 11; Section 2.1), designing-with widens the design question of which properties to give a robot to the material, spatial, kinaesthetic and dramaturgical conditions that let a relation take form, and asks whose capacities they privilege and which relations they close down. Our more-than-human prototyping does this by centring on transcorporeal perspective-taking, with designers and artefacts moving as hybrid bodies, individually and collectively. This coupling intervenes in top-down design approaches by mobilising aesthetics as embodied, relational meaning-making with other-than-human bodies (Gemeinboeck 2021: 2–3; Johnson 2007, 2018).

**The HRX framework of transcorporeal perspective-taking.** This article articulates the HRX framework (Gemeinboeck and Saunders 2023), which unfolds through a recursive trajectory of attunement, embodied empathy and resonance across human and other-than-human bodies (Section 2.4). Our dancer collaborators practise it in PBM and re-enact it in each *Alloyed Bodies* performance (Gemeinboeck et al. 2026), and the HRX Theatre scaffolds it for participants, whose accounts trace the trajectory recursively, with resonance already surfacing where they describe their first moments of connection (Section 4.2).

[44] Participants had the option to also map their relation midway through the day; Section 4.2 counts only the first and final maps since only three of the five workshops offered this option.

**The HRX Theatre.** The HRX Theatre brings together the HRX Toolbox (Table 1), the core concepts, methods and practices we have developed over the past decade, and opens the framework to stakeholders in HRI, scaffolding PBM design and RBM relation-making across four stages for people without dance training (Section 3). Two new tools turn participants' experiences into embodied design material: (1) the Relational Body Map allows them to map their felt sense of other-than-human embodiments (Sections 3.2 and 4.1); and (2) the inside-out design methodology begins from their first-person bodily experience of an unfamiliar morphology and carries what emerges in their coupling with the artefact into form and behaviour, in dialogue with the sociomaterial context (Section 3.2). Scaffolding their bodily explorations in this way, we found, can seed more-than-human relationships that don't rely on assumptions about robots or on familiar roles projected onto the artefact. For one participant, the cube costume "brings with it all the default assumptions about a cube", yet "as you zoom in you get so much detail" (P11, HRI'25), and another came to use it "beyond the tool of expression", which "was only possible by actively, physically engaging with the cube" (P13, OzCHI'24).

**The PBM dataset.** After embodied attunement, PBM carries designing-with into robotic design, with the PBM costume serving to "support the development of a repertoire of movement qualities that are specific to the robot's morphological form" and to capture movement data for a robot resembling its shape (Gemeinboeck and Saunders 2023: 55). This more-than-human movement language is shaped by the robot's morphological and material proposition, context and purpose, and PBM can probe, explore and enact each.[45] The robot's mechanics follow, again from the inside out, the kinetic and dynamic requirements of the costume's recorded motion.

The PBM dataset returns to the core of our design approach, publishing a first release of PBM motion-capture recordings generated by a dancer–costume coupling (Appendix A), annotated by a dancer and certified movement analyst who performed all its recorded sequences, through a qualitative movement analysis adapted to the cube's rigid, non-humanlike body.[46] To our knowledge, no existing dataset records the motion of a non-humanlike shape inhabited by a human performer,[47] and its systematised coding proposition is a contribution in its own right, capturing, for machine learning, the qualities of a body without limbs or face through its dynamic contact with the ground. The coding follows the PBM costume's movement language, whose expressive and relational capacities unfold along the edges and corners on which it tips, pivots, twists and lands with varying impact. A key discovery of PBM was that movement knowledge and its relationality stay embedded in the motion-capture data (Gemeinboeck 2021: 12; Gemeinboeck and Saunders 2018: 573), preserving movement qualities that every artefact taking them up, the Cube Performer included, re-embodies through its own materiality.[48] Its couplings resemble those we demonstrate in our workshops (Stage 3, Section 3.2). Offered, like the HRX Toolbox and the Relational Body Map, for others to take up, the dataset closes the loop that began with PBM and aims to keep it open.

---

[45] While the Cube Performer's purpose was to perform with human performers and a troupe of other cubes, a delivery robot in a hospital, for instance, developed with PBM/RBM would be oriented towards task efficiency and safety while still integrating playful choreographed qualities, making its utilitarian presence more interesting and suitable for shared, social environments. We explored such a hallway mode with a cube costume and three dancers in the lab in 2023 (unpublished).

[46] The movement coding derived from this qualitative movement analysis (Appendix A) was co-developed by the first two authors and the last author.

[47] Based on a limited search of ACM Digital Library and IEEE Xplore (28 November 2026), existing sets record human bodies labelled for emotion (Fourati and Pelachaud 2014; Zhang et al. 2020) or dance conditioned by music (Li et al. 2021), robot-arm motion labelled for Laban Effort qualities (Nwagwu et al. 2026), or an operator's teleoperation of a biped across moods (Christen et al. 2025).

[48] We explored whether the costume's movement qualities carried into the mocap data and the robot's embodiment of it in three ways. In 2019, we did a study with five movement and five design experts for which we trained the Cube Performer on a specific PBM movement set we choreographed and recorded with choreographer Tess de Quincey and dancer Linda Luke. Study results show that nine of the ten experts described the robot's movement in words matching the choreographer's movement-quality prompts (light and airy, boisterous and chunky, playful and unpredictable), independent of the order they encountered them in (Gemeinboeck and Saunders 2019). Further, Roos van Berkel, a certified Laban movement analyst, described 69 sequences solely through a visualisation of the motion-capture data, having neither seen the video documentation nor experienced PBM, and with the choreographic prompts withheld until her analysis was complete. Her descriptions closely tracked the dynamics the prompts had invited; e.g., sequences prompted as 'floating' or 'big amplitude' read to her as 'sustained time with soft, light landings' or 'bigger turns covering more space'. Finally, the second author, who coded the dataset, spot-checked her codes against mocap recordings of coded sequences re-performed by the Cube Performer. None of these offers external validation of the dataset's codings, but together they lend strong support to our observation that the qualities of the performer-costume coupling carry across into the mocap recordings, and from there into a visualisation of those recordings or a re-embodiment by the robot.

## 5.2 Designing-with nonhuman bodies: situating HRX in HRI practices

HRX shares ground with puppetry and animation, and with participatory approaches, in HRI design. We argue that HRX expands both by opening up a transformative and generative prototyping playground that places the designer (in the HRX Theatre, the participant) in the middle of the encounter.

**Puppetry and animation.** Puppetry and animation practices in HRI approach a robot's body and movement in different ways. Jochum et al. (2014) emulate puppeteers' control of string marionettes to create a character "recognizable to the spectator" (111). Bleeker's (2026) ensoulment, a term she takes from the practice of puppet and object theatre maker Ulrike Quade, starts from exploring what a robot's morphology can express. Ensoulment aligns itself with "a new materialist understanding of agency as a more-than-human phenomenon" (690), while also naming "a rudimentary sense of character or identity that can be perceived as the driving force behind its actions" (692). Disney's bipedal robot, which combines animation and live puppetry, starts from a character and aims at believability for its audiences (Grandia et al. 2024: Abstract). Its proportions and range of motion were shaped through animation studies, so that its morphology and kinematics are "driven by creative intent, rather than by function" (Sections I and III). Similar to PBM, where the Cube Performer's mechanics follow the costume's recorded dynamics, movement here has informed the robot's mechanics, opening up "expressive robot characters outside the typical anthropomorphic or zoomorphic morphologies" (VIII).

Each of these practices, in its own way, orients the robot's movement towards those watching. We claim that HRX extends them by orienting the robot's movement dynamics, and the resonances they open up, towards transcorporeal attunement and what emerges from it, taking its point of view from within the coupling, where relations are enacted through intra-action in the encounter (Gemeinboeck 2021: 8; Section 2.1).

For human-robot relationships, orienting movement towards those watching casts the human as a spectator and hands the movement's generative force to what it is taken to express. Success then hinges on an interiority perceived behind the movement, a recognisable character (Jochum et al. 2014), a sense of personhood (Bleeker 2026), a believable character (Grandia et al. 2024) or, for Christen et al. (2025), a recognisable mood. Grandia et al. (2024) report that audiences often do not notice the live puppeteer, whose visible presence can reduce "believability", and credit the robot with the puppeteer's attention (Section VII.D); here, concealing the very relation that produces the effect is part of the craft.

*Alloyed Bodies* performances and the HRX Theatre's relation-making dissolve this conundrum by shining a spotlight on the more-than-human coupling that generates the relational, hybrid movement dynamics. What this coupling makes perceptible is agency in the making (Barad 2007), as human and other-than-human participants become differently capable in-relation (Section 2.1). Materialising Barad's feminist account of enacted agency through HRX opens up a new path for robot design. Freed from having to know its spectators in advance, HRX does not privilege a human perceiver and instead probes latent relational possibilities from the middle of the encounter. In HRX, movement is thus constitutive, the generative force of the relation itself (Kinetic Co-Becoming, Section 4.2), and what (literally) matters is transcorporeal resonance, a relation taking hold across radically differently constituted bodies. The artefact transforms through this resonance, as PBM's movement language and the mechanics derived from it turned a cube into a performer (Section 5.1).

To be recognised, a robot's difference has to be translated into categories the spectator already holds, and an aesthetics of resemblance often carries into each encounter the stereotypes its appearance cues activate (Perugia et al. 2023: 430; Section 1.1). Yet for those in the middle, coupled and moving with the artefact, difference does not need translating. "One tries to build a relationship through other sensory impressions" (P29, VIE'23), with no detour through familiar categories.

Attuning like this took "time to move + not move / to enact + respond" so as not to end up "'controlling' the outcome too much" (P23, MEL'25). Another found "opportunities of interaction" that felt "very natural, coming directly from the awareness, and not from thinking/planning from above" (P10, HRI'25; Section 4.3), and one participant's feelings changed through exploring "(bodily) how to move together. Not as separate entities" (P32, VIE'23).

Difference becomes relational—difference-in-resonance (Section 2.4)—and a relational-performative aesthetics keeps it negotiable, as participants' final Relational Body Maps have also registered, with a third choosing "more than human" to describe the artefact (Section 4.2). Recent research points the same way, with Jastrzab et al.'s (2024) exploratory analysis suggesting that brain activity involved in attributing mental states is better predicted by how social a robot partner seemed to participants than by its human-likeness (4–5); the authors tentatively trace this to unmeasured machinic behaviour, as when their mechanoid, a tabletop robot with expressive eyes but no other human-like features, lost at rock-paper-scissors and "slammed its forklift on the table while moving around in circles in protest" (5); they conclude that "physical features denoting human-likeness may not be the most important consideration" (5, 7).

Having taken the perspective of a robot body through their own bodies (Section 2.4), HRX Theatre participants bring an inside embodied perspective even to what they witness from outside. A spectator stands outside both the robot's embodiment and the encounter, watching a relation between others. Whether the body moves-with the artefact from inside or acts on it from outside changes not only how movement is perceived but also its dynamics. According to our lab experiments[49] and participants' feedback, puppeteering the costume from outside (literally) handles it as an instrument, as for one participant, who found it "easier to empathise from inside the cube. From outside, it feels more tool-like and evokes thoughts of what can I 'do' with it" (P18, OzCHI'24). The kind of coupledness thus shapes a robot's movement dynamics and relational potential, which is what the PBM dataset carries forward (Section 5.1). The outside position of a spectator also arrests current participatory practices in HRI, where people mostly assess a finished robot or inform its design without ever being part of the encounter.

**Participatory and embodied approaches in HRI.** The HRX Theatre aligns itself, albeit with distinct differences, with practices in and around HRI that enact relationships with robots and other technologies, among them experience prototyping (Buchenau and Fulton Suri 2000), bodystorming for robot programming (Porfirio et al. 2019), speculative enactment (Elsden et al. 2017), theatre-based co-design through collaborative improvisation (Sirkin et al. 2016) or with a puppeteer and care stakeholders (Alcubilla Troughton et al. 2026), and contact improvisation between dancers and robot arms (Benford et al. 2025).

Carreno-Medrano et al.'s (2026) review of 102 participatory HRI studies finds that participants mostly met commercially available robots or their images and took part predominantly as informants and partakers, roles that feed insights and ideas into a design without bodily shaping it (17, 23, 25). In such studies, the robot's embodiment is a finished form to be assessed from the outside, as spectators would, rather than a morphological and material proposition to attune to and move-with, and the encounter itself is often only talked about, sketched or storyboarded. Even practices that enact human-robot relationships tend to place people as users of a future product or service. Bodystorming, for instance, looks at "a (not yet existing) product from a user's perspective" (Gemeinboeck 2021: 11, n. 21), and speculative enactments intervene in familiar everyday routines to make a speculation consequential for their participants (Elsden et al. 2017: 5387, 5393). Featuring an unfamiliar, explicitly machinelike morphology, the HRX Theatre deliberately withholds the familiar templates through which a new technology is usually made legible, the pet, the helper or the rendered face (Lee et al. 2017; Björling and Rose 2019). The artefact thus cues none of what Weiss and Spiel (2022: 501) call "the robot narrative", leaving participants to discover its relational potential through their own moving bodies.

[49] In an unpublished study in 2023, we motion-captured the cube costume performing the same movement trajectories, either puppeteered from outside by a dancer with experience in puppetry or moved-with from inside (PBM), and the team could tell the two apart from the visualisations of the recordings alone, above all through weight-related dynamics that puppeteering did not carry into the recording at the same scale. PBM dancers who, in our early PBM experiments, puppeteered the costume from outside described it as controlling the artefact rather than moving-with it (Gemeinboeck 2021: 17; Gemeinboeck and Saunders 2017).

People who live and work with robots are not spectators but share space with robots, negotiate, move and communicate with them. One participant first thought the artefact "needs to 'serve' me", then "realized that I want/can take the artefact into consideration. Two bodies in space, not just one" (P33, VIE'23; Section 4.2). Participants across all five workshops reached for the language of partnering, a dancer's term for giving and taking weight and staying in the exchange without leading it. They described the cube as "my dancing partner or a collaborator rather than a prop or merely a box with no sense or emotion" (P19, OzCHI'24), "a fellow collaborator" (P8, HRI'25), "my partner cube" (P25, MEL'25) and "Companionable" (P1, ISEA'24), or themselves and the cube as "on equal levels" (P30, VIE'23). Partnering builds mutual readability from inside the exchange, grounded in the robot's own dynamics rather than in a perceived interior agency, as one participant made explicit in feeling the artefact to be "more of a collaborative partner, although not in the sense that it has any conscious thoughts or agency" (P18, OzCHI'24).

Our more-than-human prototyping also reverses the order of product and relation, starting from the relationship and letting the product take shape out of it (Stage 4, Section 3.2), whereas experience prototyping explores "what it might be like to engage with the product, space or system we are designing" (Buchenau and Fulton Suri 2000: 425). In HRX, the relation grows, and with it the design of the robot, as participants affect, are affected and bodily effect the artefact in turn (bodying-thinging, Section 2.3.3). One participant's connection "was initiated by extending my feet into the interior of the box so that the border between my body and the box was broken" (P14, OzCHI'24). Where participation in HRI tends to thin out at the building stage (Carreno-Medrano et al. 2026: 36), the HRX Theatre, especially with added motion capture (Section 5.3), could carry the relational qualities enacted and discovered in the encounter into robot design.

## 5.3 Limitations and future work

The five workshops served to develop the HRX Theatre (Section 4.1), so participants' accounts trace a method in the making, and the shifts they describe emerge from their encounters rather than from a condition we isolated. Each workshop was a first encounter of a day or less, whereas our dance collaborators have worked, choreographed and designed with the costume and the project's proposition for several months, often years. In line with this, the attunement-oriented, embodied playground of the HRX Theatre asks for a facilitation team that is prepared, attuned itself and experienced with the HRX Toolbox, since this team keeps the process smooth and playful for people of very different bodies, capacities and backgrounds. Taking it up in HRI requires building this capacity with choreographers, dance performers and other movement experts, to harness their kinaesthetic awareness, movement knowledge and improvisational, embodied problem-solving capacities (Gemeinboeck and Saunders 2025). Movement and performance expertise already has a place in robot design (LaViers and Maguire 2023; Hoffman and Ju 2014), and its significant potential for HRI is increasingly recognised.[50]

So far, every HRX Theatre workshop has worked with cube costumes, and the couplings participants describe are couplings with this one morphology. The format need not rely on the cube, as long as the costume can be inhabited or worn and its shape stays simple. In our early PBM research, in which dancers inhabited and moved-with a variety of shapes and materials (Figure 2; for further experiments, see Gemeinboeck and Saunders 2017), we found that the simpler the form, the more attention shifted to the kinaesthetic experience of the dancer–costume coupling and emerging relational dynamics,

[50] See the call for the special session "Skillful Practices in Social Robotics and HRI – Approaches from the Performing Arts" (Bleeker et al. 2026), International Conference on Social Robotics and Art (ICSR 2026 + ART), London, 2026.

whereas many moving parts or a reconfigurable structure drew attention to what the artefact 'does' and how it works, overshadowing subtler movement qualities (Gemeinboeck and Saunders 2017: 3–5). Prebuilt costumes of differing shapes would let participants attune to more than one morphology and feel how each shape shifts the coupling and the resulting relationships. An additional day would allow participants to design and build their own uniquely shaped costumes, taking the HRX Theatre back to where PBM began, when the shape was still open and found through more-than-human movement.

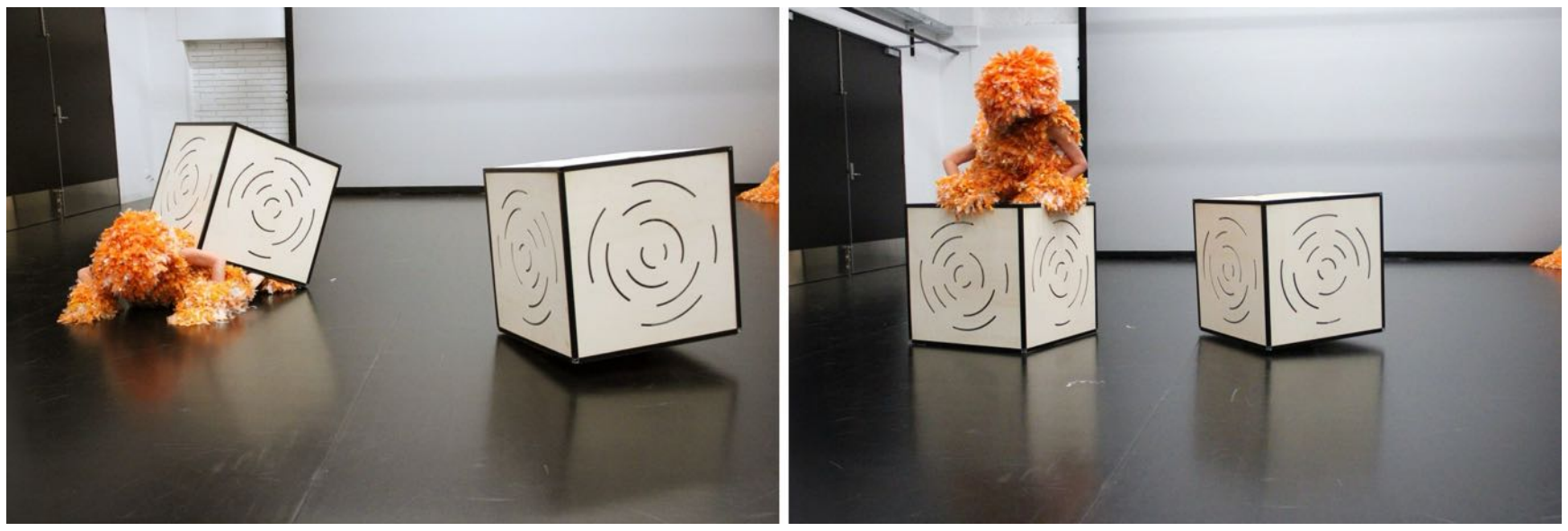

Figure 12. Creature–cube encounters, with Katrina Rank, Melbourne, 2025. Photos: P. Gemeinboeck.

Future iterations of the HRX Theatre could also include a motion-capture day, carrying participants' embodied experiences and relationships into the PBM stages from which a robot's movement and mechanics are developed. Recording their own couplings with the costume and working with their data live, participants could compare what they felt with the kinetic and temporal traces captured in the motion data. A wearable costume could serve as a provisional bodily interface for stakeholders who will live or work with a robot, before that robot's morphology and relational behaviour are fixed, akin to technology probes (Hutchinson et al. 2003) and Gaver et al.'s (2004) ludic prototypes.

Finally, the HRX Theatre's open, embodied format also invites transcorporeal perspective-taking with a wider range of bodies. Its workshops already brought participants of differing bodies and capacities into relation with the artefact (Section 4), and a recent lab experiment staged encounters between three differently constituted embodiments, the Cube Performer, a cube costume and the soft, birdlike "creature" of a dance artist whose practice centres on metamorphosing with her costumes into imagined beings, to probe how the artefact transforms and resonates with different bodies, human and other-than-human, widening bodying-thinging (Section 2.3.3) beyond the rigid cube (Figure 12).[51] In its coupling with the creature, the cube resonated at another frequency, extending and being extended in ways quite unlike its couplings with human bodies. This matters for HRI, since a robot shares space with people of differing bodies and capacities, with bodies extending things (and vice versa), and with other machines, shifting its resonant frequency with each of them.

# 6 CONCLUSION

This article set out to ask what differently constituted bodies can generate together once design no longer assumes human-likeness as the ground of sociality. Designing-with approaches this question relationally, from within the encounter, through the HRX framework and the HRX Theatre. Drawing on a feminist new materialist understanding of agency as enactment (Barad 2007), we understand the encounter as a site of intra-action, with neither two separate agents interacting nor a privileged human perceiver (Gemeinboeck and Saunders 2023). Favouring relationality and movement over visual appearance in robot design opens up a robot's unique social potential, starting from its own morphology and material-relational affordances, and allows new meanings to be enacted in each encounter (Gemeinboeck 2021).

[51] "Creature" is the term dance artist Katrina Rank uses for her transformed costumed body (https://katrina-rank.squarespace.com/creature). In her practice, which she calls Costumography, Rank moves in continual physical exchange with her costumes' weight, texture, sound and structure rather than wearing them as fixed garments (https://www.instagram.com/p/DYQtMiCgYtb/).

The HRX Theatre opens this relational stance to others, rendering it experiential within a day. Participants with and without dance training moved from meeting a strange box to partnering with it, and resonance can surface already at first contact. One participant moved from experiencing "the box as an object in the beginning" to "feel[ing] that the box was moving with me" (P20, OzCHI'24). Transcorporeal perspective-taking can thus be scaffolded and practised, recursively, extending both current HRI approaches and possible relationships with robots. Participants shaped their cube's relational capacities; each group's cube became a different artefact-performer, from a guide robot for vision-impaired people to an alien creature or a spiral generator, evoking distinct meanings and empathy in those witnessing it (Section 4.3).[52]

These findings and material outcomes ground the article's three contributions, the HRX framework of transcorporeal perspective-taking, the HRX Theatre as an embodied, participatory methodology for more-than-human prototyping, and the Performative Body Mapping (PBM) dataset as a hybrid movement language for others to take up.

Looking beyond the human mirror, HRX attends to what the encounter generates, body and artefact reshaping each other. It was the relation between dancer and costume in PBM that gave the Cube Performer both its mechanics and, through them, its expressive and relational movement capacities. In the HRX Theatre, participants started this transcorporeal journey, designing-with an artefact's material affordances, with one tracing its transformative trajectory in a single line, "Object – collaborative non-human – human-box hybrid" (P21, OzCHI'24). Our concept of difference-in-resonance (Gemeinboeck et al. 2026) names this more-than-human relation-making, rendering difference meaningful by turning the 'deep asymmetries' between humans and machines (Suchman 2007: 11) into design resources. Moving-with the artefact, in both *Alloyed Bodies* and the HRX Theatre, body and thing become something else, bodying-thinging, set in motion by the difference resonating across them. Since no designer brings this bodying-thinging about alone, designing-with actively avoids controlling outcomes and stays open to what bodies and things might become together. Designing here never ends, as every encounter opens opportunities anew for perspective-taking between bodies to grow our more-than-human relationships.

## Acknowledgements

The authors would like to thank all participants of the HRX Theatre workshops and our artistic collaborators, choreographers Anne O'Keeffe, Tess de Quincey and Katrina Rank; dance performers Felix Palmerson, Siobhan McKenna, Arabella Frahn-Starkie, Marion Tränkle, Linda Luke and Kirsten Packham; composers Adam Nash, Robert Downie, Ivo Bol, and Dennis Mulder; and Laban movement analyst Roos van Berkel. From earlier stages of the project, we also thank our collaborators Rochelle Haley, Maaike Bleeker, Sarah Levinsky, Marie-Claude Poulin, Katrina Brown, Lesley van Hoek and Dillon McEwan.

This research was partially funded by the Australian Government through the Australian Research Council's Discovery Program (Future Fellowship FT190100567, awarded to P. Gemeinboeck, and Discovery Project DP160104706), by the Austrian Science Fund (FWF) under its PEEK (Programm zur Entwicklung und Erschließung der Künste) program (FWF AR 545, grant DOI 10.55776/AR545), and by Creative Victoria.

For this article, we reviewed and refined both the coding and the assignment of responses to the themes (Section 4.1). In this third pass, we used Claude (Anthropic; Sonnet, Opus and Fable models, March to November 2026) to assist in checking the coding and theme assignments; the first author made every final assignment. Claude was also used for some background research and reference checking and, working from our own notes, writings and research materials, to edit passages of text and to prepare figures. The authors made all decisions and take full responsibility for the content.

[52] Observed throughout our review of the three full-day workshop recordings with Anne O'Keeffe (January and February 2026, unpublished transcripts; Section 4.3).

## Author contributions

P. Gemeinboeck (PG) directed the HRX research, conceived and wrote the paper, and led all five HRX Theatre workshops and the data mapping; A. Rochette (AR), S. Hutchison (SH) and K. Mah (KM) co-developed HRX Theatre activities and co-facilitated individual workshops; KM carried out the initial coding and a preliminary clustering of participant responses; AR and SH contributed to MML's performance-making practice; AR also co-developed the HRX attunement protocol and co-choreographed Alloyed Bodies [MEL-1-1-1] with PG, and performed all PBM dataset sequences and carried out their qualitative movement analysis (MOA) and coding; R. Saunders (RS) led the PBM motion capture, designed and built the Cube Performer, and developed and built the PBM dataset; AR, PG and RS co-developed the movement coding scheme.

# APPENDIX A: THE PBM DATASET

## A.1 The dataset

The dataset is organised by sequences, collected together into series, and contains 233 motion-capture sequences (2.5 h) of a cube-shaped costume, 75 × 75 × 75 cm, inhabited and moved by a dance performer, recorded in two sessions. This first release comprises the annotated recordings from a larger body of PBM motion capture, and we intend to expand the published dataset in future releases. Every sequence is annotated with a movement coding derived from a qualitative movement analysis (A.3). The dataset consists of plain-text files. Each sequence is a CSV file of time-stamped poses (position in metres, orientation as a unit quaternion), accompanied by a JSON record of its preparation (A.2); each session has a capture configuration. An index lists every sequence with its series and prompt. The movement coding is given as CSV files, alongside six kinematic metrics per sequence computed from the motion data, a datasheet, the guide and an atlas of every series' coding (Figure A1). The dataset is released under a CC BY-NC 4.0 licence and is available on Figshare at https://doi.org/10.6084/m9.figshare.35309974.v1.

Each series is built on a choreographic score. A *series* comprises variations of one short *score* (4 to 14 per series), each performed with a different *choreographic prompt*: a word given to the performer that alters how the score is moved while its spatio-temporal organisation is kept. One variation per series, the *Plain*, is performed as close to the score as possible and serves as the series' reference. The prompts name qualities of movement or of relation, such as "generous", "sporadic" or "haughty", and the index gives each sequence's prompt. A *sequence* is one recorded variation; a *movement* is one segment of a sequence. Sequences last from 6.5 s to 194.8 s (median 31.7 s). Table A1 lists the series.

## A.2 Motion capture and preparation

The sequences were captured with an HTC Vive (SteamVR) system, using a single tracker mounted on a rod 0.5 m above the centre of the costume's top face. Only a single point was tracked; as the cube is rigid, its pose follows from the tracker's. The tracker logs were converted to one CSV file per recording, with the tracker's offset removed, so that positions refer to the centre of the cube's top face. Samples were delivered by the tracker 35 ms apart. Preparation corrected two capture artefacts: loss of tracking and ringing. Loss of tracking produced recordings with missing samples that were replaced by interpolation. Ringing occurred because the tracker's mount oscillated after a jolt; this was identified and removed.

Table A1. The series of the dataset by session, with the number of sequences and their duration (min:s).

| **Falmouth, 2018** | | |
| --- | --- | --- |
| **Series** | **Seq.** | **Duration** |
| Micro Movement 1 | 10 | 4:41 |
| Micro Movement 2 | 10 | 3:15 |
| Micro Movement 3 | 10 | 3:41 |
| Micro Movement 4 | 10 | 7:54 |
| Micro Movement 5 | 10 | 5:05 |
| Micro Movement 6 | 10 | 4:08 |
| Micro Movement 7 | 10 | 3:20 |
| Micro Movement 8 | 10 | 1:57 |
| Micro Movement 9 | 10 | 3:14 |
| | **90** | **0.6 h** |

| **Vienna, 2019** | | |
| --- | --- | --- |
| **Series** | **Seq.** | **Duration** |
| Inside / Outside (combined) | 22 | 14:01 |
| Cube, Corner, Direct | 13 | 11:05 |
| Cube, Edge (combined) | 27 | 25:09 |
| Cube, Flat | 14 | 6:48 |
| Cube, Sliding Force | 11 | 10:16 |
| Cube, Turning Inertia | 11 | 14:43 |
| Cube, Weight Transfer | 13 | 10:17 |
| Cube, Weight | 12 | 6:41 |
| Attuned / Attuning (combined) | 20 | 13:46 |
| | **143** | **1.9 h** |

### A.3 Movement coding

Audrey Rochette, who performed all sequences, coded them using Movement Observation-Analysis (Harbonnier et al. 2021). Within a series, the sequences are aligned in a grid, one column per movement of the score (Figure A1). Each movement is assigned a time code and a spatial descriptor; each sequence is assigned a qualitative descriptor.

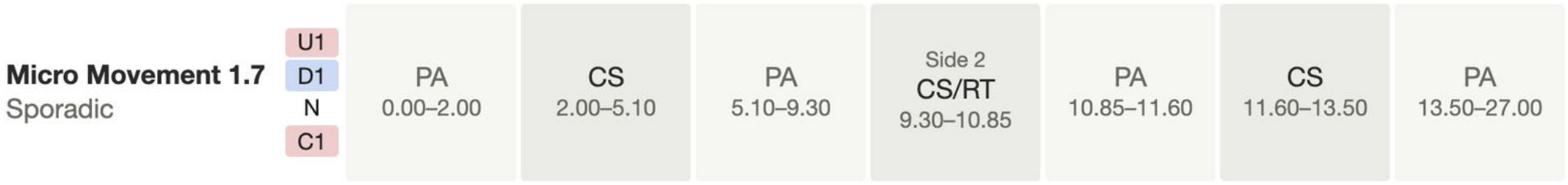

Figure A1. One sequence in its series' grid (Micro Movement 1.7, prompt "sporadic"): its tonal signature and its first movements, each with its Spatial Descriptor code, its time in seconds and the side of the cube noted with it.

**Spatial Descriptors.** The 233 sequences hold 2937 movements (4–39 per sequence, median 11). They use 25 action codes, the most common of which are in Table A2, and four anatomy codes. Low-level action codes name the simplest movement components (lift, elevate, go down, flatten, rotate, translate, slide, pause); high-level codes name recurring figures composed of them, such as the sliding turn, coded SLT for a slide with a rotation. Anatomy codes identify parts of the cube; bottom edges (BE) and vertices (BV) of the cube are used to code movement relative to the ground; direction is given relative to the cube, through a vertical plane (VP) or edge (VE). A code may join action and anatomy codes, e.g., LIBE is a lift (LI) of a bottom edge (BE), SLVP a slide (SL) towards a vertical plane (VP). Codes are combined using signs; / indicates two codes in parallel, e.g., DO/RT means going down while rotating; + indicates a sequence, e.g., TW + DO means the cube twirls, then goes down; and ' indicates a change of vertex, edge or plane between successive movements, e.g., SLVP then SLVP' means a slide towards one plane, then towards another.

**Qualitative Descriptors.** Each sequence is graded on four tonalities, each running between a condensed and a dilated pole, which correspond to the fighting and indulging poles of Laban's Effort factors: Spatial (Unidirectional, U, and Multidirectional, M), Temporal (Accelerated, A, and Decelerated, D), Weight (Heavy/strong, H, and Light, L) and Flow (Controlled, C, and Unhindered, U). A tonality is graded at two levels either side of neutral (N): a grade is the pole's initial and its level, as in U2 (Unidirectional 2) or L1 (Light 1). Where a tonality alternates between its poles within a sequence, the more significant quality is graded and the alternation is marked with an asterisk (L2*).

Table A2. The five most common low-level and high-level action codes, by the number of movements that contain each.

| **Low Level** | | |
|---|---|---:|
| **Code** | **Action** | **Movements** |
| PA | To Pause | 1419 |
| DO | To Go Down | 583 |
| LI | To Lift | 401 |
| SL | To Slide | 365 |
| RT | To Rotate | 283 |

| **High Level** | | |
|---|---|---:|
| **Code** | **Action** | **Movements** |
| SLT | Sliding Turn | 340 |
| ST | To Make a Step | 95 |
| WA | To Walk | 88 |
| TL | Temps Levé | 82 |
| BO | To Bounce | 74 |

**Scores.** Each series has a score: a heading above its grid giving, per column, the code of the Plain or, where a movement changes substantially across the series, the codes it takes. A variation that leaves out a movement of the score has an empty cell in that column, and a movement may span several columns.

**Validation.** The analysis followed MOA's method, from first impressions to the identification of movement parameters, with a two-stage check: each sequence against its series' Plain and the other variations, then grades across series, so that a grade has the same meaning in every series. The coding reflects a single analyst's reading and has not been assessed for inter-rater agreement; it is offered as a systematised coding proposition.

## A.4 The Cube Performer

The mechanical design of the robot was derived from over 10 hours of PBM motion capture. The Cube Performer (Figure A2) carries an outer shell of the costume's dimensions on a Stewart platform (six linear actuators), which positions the frame in six degrees of freedom. The platform is mounted on a holonomic Kiwi drive (three omnidirectional wheels at 120°), which translates and rotates the robot on the floor. Table A3 gives the robot's ranges. Because roll and pitch combine, the frame's tilt is limited to approximately 30°. Two identical robots were built.

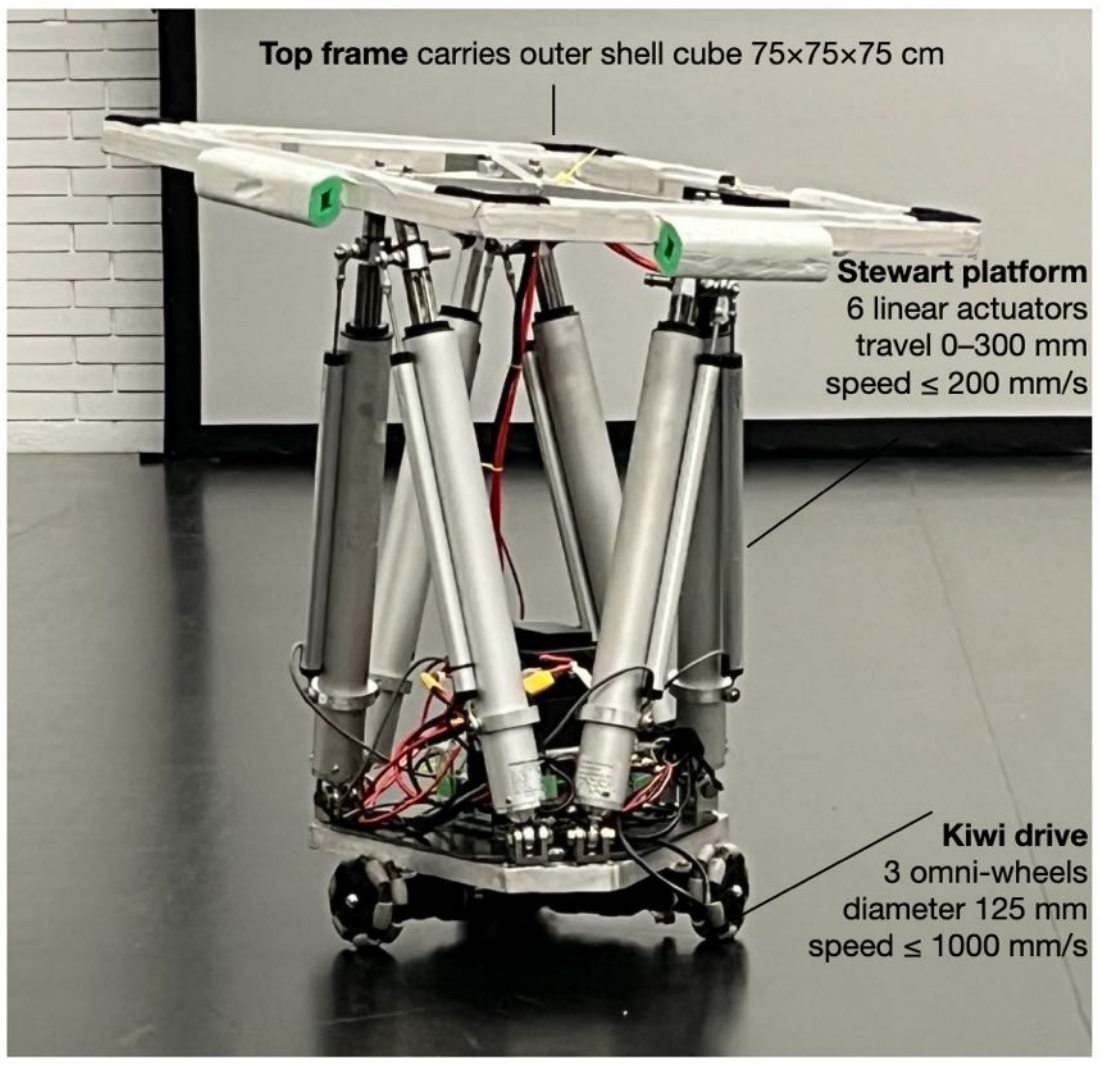

Figure A2. The Cube Performer without its outer shell. Measurements and speeds are for individual components.

Table A3. Ranges of the Cube Performer. The platform's limits were determined by tests in which the costume met the floor or the robot's base.

| **Motion** | **Range** |
|---|---|
| Roll and pitch | ±22.5° each (±30° combined) |
| Yaw | ±45° |
| Translation | ±200 mm |
| Lift | 525–790 mm |
| Travel speed | ≤ 500 mm/s |